%% file: adage_arxiv.tex
\documentclass[sigconf]{acmart}

\AtBeginDocument{%
  }

\IfFileExists{latexml.sty}{\usepackage{latexml}}{\let\iflatexml\iffalse}

\iflatexml\else
\copyrightyear{2027}
\acmYear{2027}
\setcopyright{cc}
\setcctype{by}
\fi
\acmConference[KDD '27]{Proceedings of the 33rd ACM SIGKDD Conference on Knowledge Discovery and Data Mining V.1}{August 01--05, 2027}{San Jose, CA, USA}
\acmBooktitle{Proceedings of the 33rd ACM SIGKDD Conference on Knowledge Discovery and Data Mining V.1 (KDD '27), August 01--05, 2027, San Jose, CA, USA}
\acmDOI{10.1145/3862868.3871168}
\acmISBN{979-8-4007-3134-1/2027/08}
\usepackage{multirow}
\usepackage{makecell}
\DeclareRobustCommand{\revision}[1]{{#1}}
\begin{document}
\setlength{\textfloatsep}{10pt plus 2pt minus 2pt}
\setlength{\intextsep}{7pt plus 2pt minus 2pt}
\setlength{\dbltextfloatsep}{12pt plus 2pt minus 2pt}
\setlength{\dblfloatsep}{9pt plus 2pt minus 2pt}
\captionsetup{skip=6pt}

\title[ADAGE]{ADAGE: Automated Discovery of Auto-Bidding via Blueprint Graph Evolution with a Wiki Knowledge Base}

\iflatexml
% Four columns on a full-width page; allow readable rows on small screens.
\makeatletter
\@ifundefined{lx@add@creator}{\let\adageHTMLAuthor\author}{%
  \newcommand{\adageHTMLAuthor}[1]{%
    \lx@add@creator[role=author,cssstyle={box-sizing:border-box;flex:0 0 25\%;min-width:min(11rem,100\%);max-width:100\%;align-self:flex-start;margin:0;padding:.2em;overflow-wrap:anywhere;--space-lg:0;--space-xs:0}]{#1}}}
\makeatother
\adageHTMLAuthor{Binbin Zuo\textsuperscript{∗}}
\email{zuobinbin2024@ia.ac.cn}
\affiliation{{\institution{Institute of Automation, Chinese Academy of Sciences}}\\{\institution{Zhongguancun Academy}}\\{\city{Beijing}\country{China}}}
\adageHTMLAuthor{Hao Zhao\textsuperscript{∗}}
\email{shiping.zh@taobao.com}
\affiliation{{\institution{Taobao \& Tmall Group of Alibaba}}\\{\city{Beijing}\country{China}}}
\adageHTMLAuthor{Liang Wu}
\email{wuliang.wu@alibaba-inc.com}
\affiliation{{\institution{Taobao \& Tmall Group of Alibaba}}\\{\city{Hangzhou}\country{China}}}
\adageHTMLAuthor{Shan Gu}
\email{gushan.gs@taobao.com}
\affiliation{{\institution{Taobao \& Tmall Group of Alibaba}}\\{\city{Beijing}\country{China}}}

\adageHTMLAuthor{Kaiwen Jiang}
\email{jiangkaiwen2026@ia.ac.cn}
\affiliation{{\institution{Institute of Automation, Chinese Academy of Sciences}}\\{\city{Beijing}\country{China}}}
\adageHTMLAuthor{Yuanheng Zhu}
\email{yuanheng.zhu@ia.ac.cn}
\affiliation{{\institution{Institute of Automation, Chinese Academy of Sciences}}\\{\institution{University of Chinese Academy of Sciences}}\\{\city{Beijing}\country{China}}}
\adageHTMLAuthor{Jian Zhao}
\email{jianzhao@zgci.ac.cn}
\affiliation{{\institution{Zhongguancun Academy}}\\{\institution{Zhongguancun Institute of Artificial Intelligence}}\\{\city{Beijing}\country{China}}}
\adageHTMLAuthor{Dongbin Zhao\textsuperscript{\textdagger}}
\email{dongbin.zhao@ia.ac.cn}
\affiliation{{\institution{Institute of Automation, Chinese Academy of Sciences}}\\{\institution{University of Chinese Academy of Sciences}}\\{\institution{Zhongguancun Academy}}\\{\city{Beijing}\country{China}}}

\adageHTMLAuthor{Jian Xu}
\email{xiyu.xj@taobao.com}
\affiliation{{\institution{Taobao \& Tmall Group of Alibaba}}\\{\city{Beijing}\country{China}}}
\adageHTMLAuthor{Bo Zheng\textsuperscript{\textdagger}}
\email{bozheng@alibaba-inc.com}
\affiliation{{\institution{Alibaba Group}}\\{\city{Beijing}\country{China}}}

\renewcommand{\shortauthors}{Binbin Zuo et al.}
\else
\author{Binbin Zuo}
\authornote{These authors contributed equally and share first authorship.}
\email{zuobinbin2024@ia.ac.cn}
\affiliation{%
  \institution{Institute of Automation, Chinese~Academy~of~Sciences}
  \city{Beijing}
  \country{China}}
\affiliation{%
  \institution{Zhongguancun Academy}
  \city{Beijing}
  \country{China}}

\author{Hao Zhao}
\authornotemark[1]
\email{shiping.zh@taobao.com}
\affiliation{%
  \institution{Taobao \& Tmall Group~of~Alibaba}
  \city{Beijing}
  \country{China}}

\author{Liang Wu}
\email{wuliang.wu@alibaba-inc.com}
\affiliation{%
  \institution{Taobao \& Tmall Group~of~Alibaba}
  \city{Hangzhou}
  \country{China}}

\author{Shan Gu}
\email{gushan.gs@taobao.com}
\affiliation{%
  \institution{Taobao \& Tmall Group~of~Alibaba}
  \city{Beijing}
  \country{China}}

\author{Kaiwen Jiang}
\email{jiangkaiwen2026@ia.ac.cn}
\affiliation{%
  \institution{Institute of Automation, Chinese~Academy~of~Sciences}
  \city{Beijing}
  \country{China}}

\author{Yuanheng Zhu}
\email{yuanheng.zhu@ia.ac.cn}
\affiliation{%
  \institution{Institute of Automation, Chinese~Academy~of~Sciences}
  \city{Beijing}
  \country{China}}
\affiliation{%
  \institution{University of Chinese Academy~of~Sciences}
  \city{Beijing}
  \country{China}}

\author{Jian Zhao}
\email{jianzhao@zgci.ac.cn}
\affiliation{%
  \institution{Zhongguancun Academy}
  \city{Beijing}
  \country{China}}
\affiliation{%
  \institution{Zhongguancun Institute of Artificial Intelligence}
  \city{Beijing}
  \country{China}}

\author{Dongbin Zhao}
\authornote{Corresponding authors.}
\email{dongbin.zhao@ia.ac.cn}
\affiliation{%
  \institution{Institute of Automation, Chinese~Academy~of~Sciences}
  \city{Beijing}
  \country{China}}
\affiliation{%
  \institution{University of Chinese Academy~of~Sciences}
  \city{Beijing}
  \country{China}}
\affiliation{%
  \institution{Zhongguancun Academy}
  \city{Beijing}
  \country{China}}

\author{Jian Xu}
\email{xiyu.xj@taobao.com}
\affiliation{%
  \institution{Taobao \& Tmall Group~of~Alibaba}
  \city{Beijing}
  \country{China}}

\author{Bo Zheng}
\authornotemark[2]
\email{bozheng@alibaba-inc.com}
\affiliation{%
  \institution{Alibaba Group}
  \city{Beijing}
  \country{China}}

\renewcommand{\shortauthors}{Binbin Zuo et al.}

\makeatletter
\g@addto@macro\@authornotes{%
  \begingroup
  \renewcommand{\thefootnote}{}
  \footnotetext{%
    This work was done while Binbin Zuo and Kaiwen Jiang were interns at Taobao \& Tmall Group of Alibaba.}
  \endgroup}
\makeatother
\fi

\begin{abstract} 
Auto-bidding requires sequential decisions under limited budgets, and developing effective algorithms remains labor-intensive. LLM-based approaches can automate this process by
treating each algorithm as a candidate and evolving candidates across generations.  Existing methods,
however, usually evolve source code directly, requiring every design
change to be implemented as executable code. Moreover, knowledge from
different search branches is not systematically organized, making prior
search experience difficult to reuse. To address these limitations, we present ADAGE, \revision{the first end-to-end application of LLM-driven algorithm discovery to auto-bidding}. \revision{ADAGE treats the blueprint graph itself as the evolutionary candidate, integrating a meta-and-design description with a computation graph. The meta-and-design description guides modifications to computational operators and their connections at the graph level. By linking design rationale with graph modifications, blueprint graphs provide a structured interface for the Wiki to distill evolutionary experience into reusable algorithmic knowledge for subsequent candidate generation.}
Across two core auto-bidding tasks, the best
discovered bidding policy improves total gross merchandise value
(GMV) by 3.1\%, while the best environment model reduces mean absolute
error (MAE) by 28.3\% relative to corresponding task-specific baselines. \revision{An 11-day online A/B test further achieves a 3.25\% increase in ROI and a 6.67\% increase in GMV.} Project blog is available at \href{https://1hhix.github.io/ADAGE.github.io/}{https://1hhix.github.io/ADAGE.github.io/}.
 
\end{abstract} 



\iflatexml\else
% Fit the full institution names in the author block.
\makeatletter
% In this paper each author's institutions share a city and country.
% Collect the distinct address fields within one printed author box only.
% Every affiliation keeps its own institution, city and country in the source.
\newcommand{\adage@printaffiliations}{%
  \let\adage@addresspart\@ACM@addtoaddress
  \let\adage@location\@empty
  \def\@ACM@addtoaddress##1{%
    \ifinlist{##1}{\adage@location}{}{\listadd\adage@location{##1}}}%
  \@currentaffiliation
  \forlistloop{\adage@addresspart}{\adage@location}}
\patchcmd{\@typeset@author@bx}{\@currentaffiliation}{\adage@printaffiliations}{}{%
  \PackageWarning{adage}{Falling back to a separate location for each institution}}
\setlength{\author@bx@sep}{3pt}
\patchcmd{\@mkauthors@iii}{\lineskip=1pc\relax}{\lineskip=6pt\relax}{}{%
  \PackageWarning{adage}{Could not adjust the spacing between author rows}}
\makeatother
\fi
\maketitle
\iflatexml
  \noindent\textsuperscript{∗}These authors contributed equally and share first authorship.\\
\textsuperscript{\textdagger}Corresponding authors.\par
This work was done while Binbin Zuo and Kaiwen Jiang were interns at Taobao \& Tmall Group of Alibaba.\par
\noindent This work is licensed under a
\href{https://creativecommons.org/licenses/by/4.0/}{Creative Commons Attribution 4.0 International License}.\\
\textcopyright{} 2027 Copyright held by the owner/author(s).\par
\fi
% Avoid stretched inter-paragraph gaps in the marked-up review copy.
\flushbottom

\section{Introduction}
\begin{figure*}[t]
  \centering
  \includegraphics[width=0.98\textwidth]{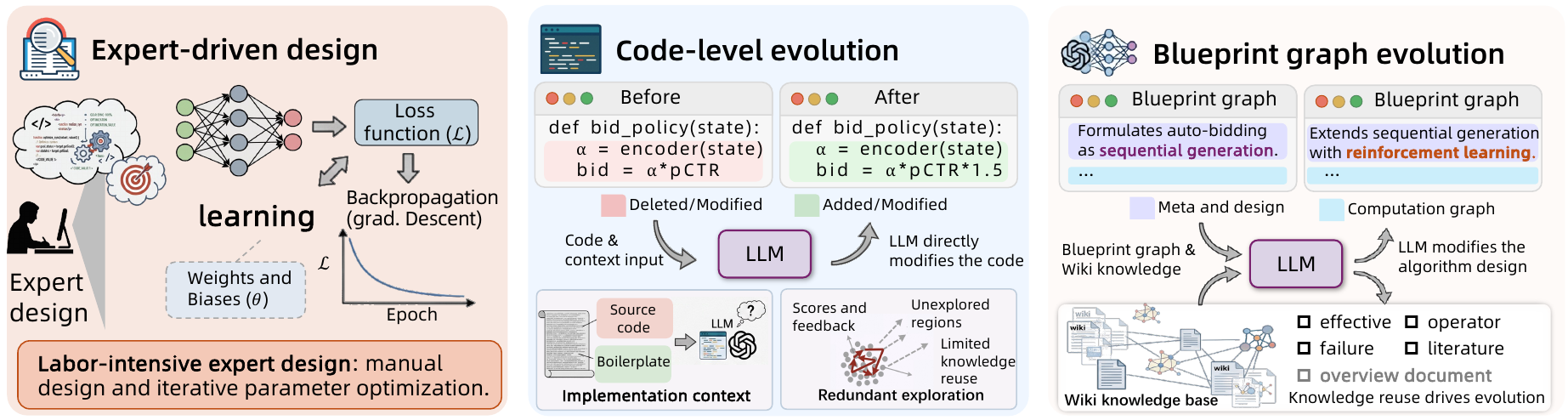}
  \caption{Comparison of three auto-bidding algorithm design paradigms: expert-driven design, code-level evolution, and blueprint graph evolution. ADAGE uses blueprint graphs to evolve high-level algorithmic design and computational structure.}
  \Description{Comparison of expert-driven design, code-level evolution in which design exploration is coupled with implementation details, and ADAGE's blueprint graph evolution using a Wiki knowledge base.}
  \label{fig:teaser}
\end{figure*}
In auto-bidding, an advertiser makes bidding decisions in a sequence of auctions under a limited budget, while auction traffic and market prices evolve over time. Modern systems increasingly use learned bidding policies and environment models to cope with this non-stationarity \cite{he2021unified}. System performance, however, still depends heavily on design choices such as state representations, temporal modules, and training objectives \cite{mou2022sustainable}. In practice, developers often begin with an established backbone and refine its components through repeated experiments. These experiments rely heavily on domain knowledge and aggregate evaluation results, making the development process labor-intensive. Figure~\ref{fig:teaser} contrasts this expert-driven design with code-level evolution and the
blueprint graph evolution proposed in this work.\iflatexml{} The \href{https://github.com/alimama-tech/ADAGE}{official ADAGE implementation} is available on GitHub.\fi

Recently, LLM-based approaches have emerged as a promising way to reduce the manual effort involved in algorithm development. FunSearch~\cite{funsearch2023} and AlphaEvolve~\cite{alphaevolve}, for example, have demonstrated code-level evolution, in which LLMs propose source code modifications and each resulting candidate is evaluated to guide subsequent search iterations. However, applying this code-level evolution to auto-bidding requires each algorithmic modification to be translated directly into an executable implementation. Since auto-bidding systems contain multiple interdependent components, even a simple design change may require coordinating multiple components to preserve interface consistency \cite{bid2x}. As a result, implementation details can dominate candidate generation, leaving less room to explore new bidding strategies.

Beyond candidate representation, automated discovery depends on how knowledge accumulates across generations. Studies of LLM agents have demonstrated the value of organizing feedback into reusable memory for repeated trials \cite{shinn2023reflexion,zhao2024expel}. However, LLM-guided evolutionary systems typically provide later generations with evaluated candidates, execution feedback, and objective scores \cite{alphaevolve}. Although these records reveal which candidates perform well, they do not explicitly connect design modifications with their outcomes or link related observations across search branches. Consequently, insights from earlier evaluations are not systematically organized, and later generations may repeat similar lines of exploration.  
To address these limitations, we propose
\underline{\textbf{A}}utomated
\underline{\textbf{D}}iscovery of
\underline{\textbf{A}}uto-Bidding via Blueprint
\underline{\textbf{G}}raph
\underline{\textbf{E}}volution with a Wiki Knowledge Base
(\textbf{ADAGE}).  \revision{ADAGE combines blueprint graph evolution with a Wiki knowledge base that links design changes to their evaluation outcomes and provides reusable knowledge for subsequent candidate generation.
We evaluate ADAGE on two core auto-bidding tasks. 
ADAGE achieves a 3.1\% GMV gain over AIGB-Pearl~\cite{aigb_pearl} and a 28.3\% macro-averaged relative MAE reduction over Bid2X~\cite{bid2x}, respectively. Our main contributions are summarized as follows:}

\begin{itemize}
\item \revision{\textbf{End-to-end application to auto-bidding:}
To the best of our knowledge, we present the first end-to-end application of LLM-driven algorithm discovery to auto-bidding.}
\item \revision{\textbf{Blueprint graph evolution:} We treat the blueprint graph itself as the evolutionary candidate, integrating a meta-and-design description with a computation graph. The meta-and-design description guides modifications to computational operators and their connections at the graph level.}
\item \revision{\textbf{Wiki-guided evolution across environments:}
By linking design rationale with graph modifications, blueprint graphs provide a structured interface for the Wiki to distill evolutionary experience into reusable algorithmic knowledge. This integration enables LLM-driven algorithm discovery to continuously evolve across environments.}
\item \revision{\textbf{Empirical evaluation and online deployment:}}
Experiments on two core auto-bidding tasks demonstrate that ADAGE achieves state-of-the-art performance.
\revision{We further validate the discovered policy through an 11-day online A/B test, achieving +3.25\% ROI and +6.67\% GMV.}
\end{itemize}

\section{Related Work}

\subsection{Auto-bidding algorithms}

Auto-bidding research focuses on optimizing bids under budget constraints, with environment models predicting market responses to support more effective policy evaluation and training. 

\textbf{Bidding policies.} Bidding policies have been developed through analytical formulations and reinforcement learning (RL)-based methods \cite{balseiro2021landscape,he2021unified,mou2022sustainable}. Offline RL methods learn bidding policies from logged auctions without online interaction \cite{kumar2020cql,kostrikov2022iql}.
Related learning paradigms, including multi-agent ~\cite{zuo2025cmip} and policy distillation~\cite{fu2026revisiting}, have also been explored to improve competitive behavior and deployment efficiency.
Recent approaches include generative bidding policies based on diffusion models~\cite{guo2024diffbid}, offline policy optimization frameworks~\cite{aigb_pearl}, and language-model-based strategic decision methods~\cite{xu2025dipllm,li2026lbm}.

\textbf{Bidding environment modeling.} Environment models predict how bids affect delivery outcomes. Early studies model auction environments through auction-level landscape forecasting \cite{ren2019landscape,li2022arbitrary} or RL-based approaches \cite{cai2017real,chen2023model}. More recent methods represent bidding trajectories as sequential data, either by adapting time-series architectures \cite{zhou2021informer,liu2024itransformer} or by formulating environment modeling as conditional next-step prediction \cite{bid2x}.
  
Existing auto-bidding studies develop task-specific bidding policies
and environment models, whereas ADAGE automates the search for
algorithmic designs across both tasks.

\subsection{LLM-guided evolutionary search}

LLM-guided evolutionary search replaces fixed variation operators with LLM-generated candidates informed by prior evaluations\cite{wu2024evolutionary}. FunSearch~\cite{funsearch2023} showed that this loop can discover compact programs for mathematical and combinatorial problems, while AlphaEvolve~\cite{alphaevolve} extended it to broader code artifacts and large-scale scientific and systems tasks. Recent work studies evaluator design~\cite{zhang2026criticsearch}, model selection~\cite{lange2025shinkaevolve}, and exploration-exploitation control~\cite{cemri2026adaevolve}. In code-level evolution, design exploration is coupled with implementation details because each candidate must be expressed as executable code. ADAGE instead uses blueprint graphs to represent high-level algorithmic design and computational structure before constructing executable code.

Beyond evolutionary search, external memory has been widely used to
carry information across repeated agent trials. Reflexion stores verbal
reflections derived from task feedback for subsequent
attempts~\cite{shinn2023reflexion}, while ExpeL extracts reusable
insights from accumulated experiences and recalls them when solving new
tasks~\cite{zhao2024expel}. More recent work focuses on how memories
are organized and maintained. A-MEM dynamically indexes and links
structured memory notes into an evolving memory
network~\cite{xu2025amem}, and empirical studies show that memory
management choices can substantially affect long-term agent
behavior~\cite{xiong2026memory}. ADAGE adapts this idea to evolutionary
algorithm discovery through a Wiki knowledge base that organizes
generation records and literature reports, providing reusable knowledge for candidate generation.

\begin{figure*}[tp]
\centering
\includegraphics[width=\textwidth]{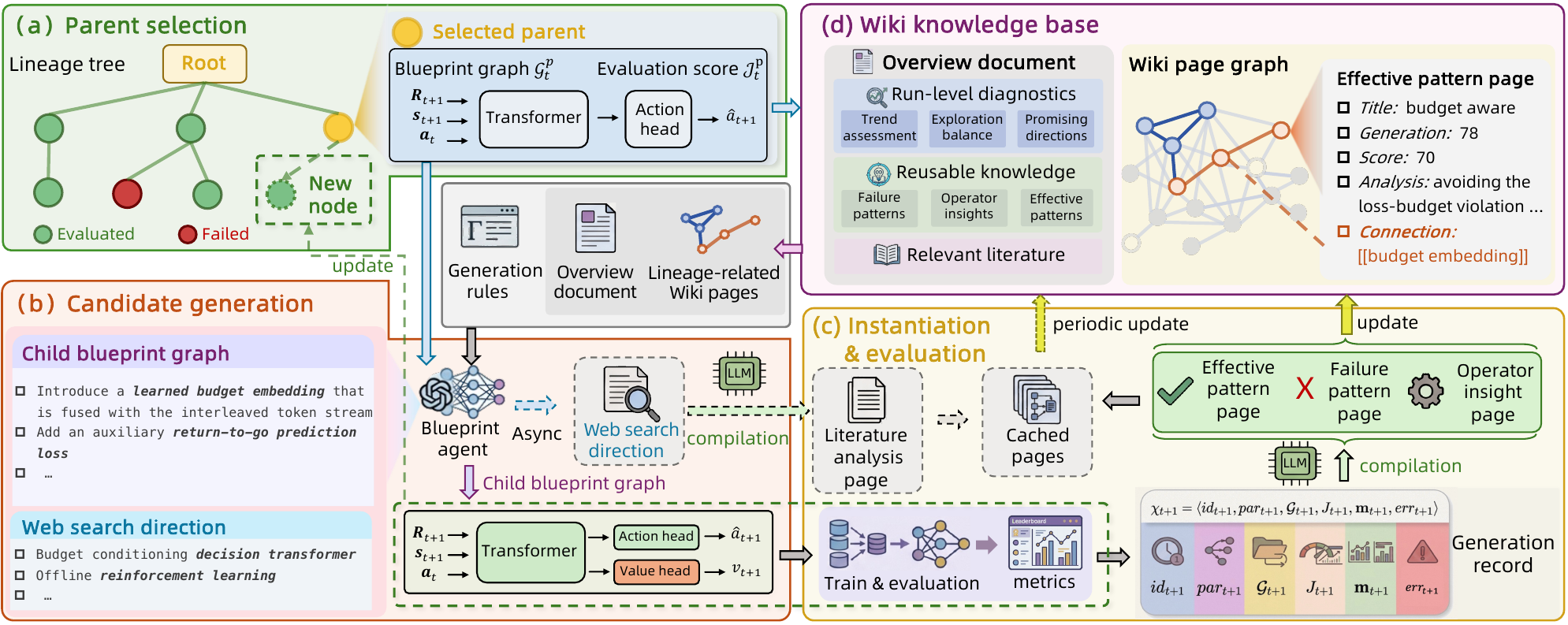}
\caption{Overview of ADAGE.
(a) Parent selection samples a parent blueprint from the candidate population organized as a directed lineage tree.
(b) Given the selected parent, generation rules, overview document, and lineage-related Wiki pages, the blueprint agent generates a child blueprint graph together with a web search direction.
(c) The child undergoes instantiation, training, and evaluation, and
the resulting outcome is stored as a generation record. The generation record is compiled
into effective pattern, failure pattern, or operator insight Wiki
pages, while completed web searches are summarized as literature
analysis Wiki pages. 
(d) Newly generated Wiki pages are added to the Wiki page graph and linked to related existing pages. Every $K_{\mathrm{ov}}$ generations, the previous overview document and the cached pages are used to generate a new overview document.}
\label{fig:overview}
\end{figure*}
 
\section{Preliminaries}
\label{sec:preliminaries}

\subsection{Bidding policy}

We consider a single advertiser in sealed-bid, second-price auctions
over a finite episode, such as one day~\cite{aigb_pearl}. Given a budget
$B>0$, the advertiser maximizes the total value of won impressions,
measured by GMV. In decision interval $d$, all impressions share a
scaling factor $\lambda_d\geq0$. An impression $j$ with predicted value
$v_j>0$ receives bid $b_j=\lambda_d v_j$ and is won at market price
$p_j>0$ if $b_j\geq p_j$. The factor is updated at $T$ fixed intervals
to adapt to changing traffic and market prices.
We model these decisions as a constrained Markov decision process
$\langle\mathcal{S},\mathcal{A},\mathcal{R},\mathcal{P}\rangle$. At
interval $d\in\{1,\ldots,T\}$, the state is
$
\mathbf{s}_d=[d,\bar{c}_{d-1},\mathbf{x}]\in\mathcal{S},
$
where $\bar{c}_{d-1}=c_{d-1}/B$ is the preceding interval's normalized
cost, and $\mathbf{x}$ contains static advertiser and campaign features.
A policy $\pi:\mathcal{S}\rightarrow\mathcal{A}$ chooses
$\lambda_d=\pi(\mathbf{s}_d)$. The auctions in interval $d$ incur cost
$c_d$, yield reward $r_d=\mathcal{R}(\mathbf{s}_d,\lambda_d)\geq0$ equal
to the value of won impressions, and induce
$\mathbf{s}_{d+1}\sim\mathcal{P}(\cdot\mid\mathbf{s}_d,\lambda_d)$.
The policy maximizes expected cumulative reward subject to the budget:
\begin{equation}
\max_{\pi}\;\mathbb{E}_{\pi,\mathcal{P}}\!\left[\sum_{d=1}^{T}r_d\right]\quad\text{s.t.}\quad \sum_{d=1}^{T}c_d\leq B.
\label{eq:autobidding_objective}
\end{equation} 

\subsection{Bidding environment modeling}

We formulate bidding environment modeling as conditional next-step
prediction~\cite{bid2x}. For campaign $i$ on day $\tau$, let
$\mathcal{C}_i^{(\tau)}$ denote its context, including the budget,
advertiser attributes, and product attributes. Its bidding trajectory is
$
X_i^{(\tau)}=
(\mathbf{z}_{i,1}^{(\tau)},\ldots,\mathbf{z}_{i,m_i^{(\tau)}}^{(\tau)}),
$
where $m_i^{(\tau)}$ is the number of records. Each record
$
\mathbf{z}_{i,\rho}^{(\tau)}
=
\left(
b_{i,\rho}^{(\tau)},
c_{i,\rho}^{(\tau)},
r_{i,\rho}^{(\tau)},
n_{i,\rho}^{(\tau)},
\delta_{i,\rho}^{(\tau)}
\right)
$
contains a bidding parameter and its time-slot label
$\delta_{i,\rho}^{(\tau)}$. The quantities $c_{i,\rho}^{(\tau)}$,
$r_{i,\rho}^{(\tau)}$, and $n_{i,\rho}^{(\tau)}$ are accumulated over
the interval from that time slot until the next bid adjustment. Since
records are created only when the bid is adjusted, trajectories may skip
time slots and vary in length. A trajectory is complete once the campaign
ends and partial otherwise.
At time slot $\delta$, let
$
X_{i,\leq\delta}^{(\tau)}
:=
\left(
\mathbf{z}_{i,\rho}^{(\tau)}
\right)_{\rho:\,\delta_{i,\rho}^{(\tau)}\leq\delta}
$
denote the ordered subsequence of bidding records available by that time,
with the records retaining their original trajectory order. The model
receives this current partial trajectory, the preceding day's complete
trajectory $X_i^{(\tau-1)}$, their campaign contexts, and the next
bidding parameter $b_{i,\delta+1}^{(\tau)}$. It predicts
\begin{equation}
\hat{\mathbf{y}}_{i,\delta+1}^{(\tau)}=
f_\theta\!\left(
b_{i,\delta+1}^{(\tau)},X_{i,\leq\delta}^{(\tau)},\mathcal{C}_i^{(\tau)},
X_i^{(\tau-1)},\mathcal{C}_i^{(\tau-1)}
\right),
\label{eq:environment_model}
\end{equation}
where $\mathbf{y}_{i,\delta+1}^{(\tau)}=(c_{i,\delta+1}^{(\tau)},
r_{i,\delta+1}^{(\tau)},n_{i,\delta+1}^{(\tau)})$ contains the cost,
reward, and win count for time slot $\delta+1$. Both the inputs and
targets are drawn from logged trajectories, so no manual labels are
required. Let
$D_{\mathrm{env}}$ contain the resulting input-target pairs
$(\mathbf{u},\mathbf{y})$. Training minimizes
\begin{equation}
\theta^{*}=\arg\min_{\theta}\frac{1}{|D_{\mathrm{env}}|}
\sum_{(\mathbf{u},\mathbf{y})\in D_{\mathrm{env}}}
\mathcal{L}\!\left(f_\theta(\mathbf{u}),\mathbf{y}\right),
\label{eq:environment_objective}
\end{equation}
where $\mathbf{u}$ contains the conditioning variables in
Equation~\eqref{eq:environment_model}, and $\mathcal{L}$ is the loss for
the three prediction targets.

\subsection{LLM-based evolutionary search}

LLM-based evolutionary search iteratively expands a population using
feedback from previously evaluated candidates. Let $\mathcal{X}$ denote the feasible candidate
space and $F:\mathcal{X}\rightarrow\mathbb{R}$ the task evaluator.
Given a parent candidate $x_t^p$ selected at generation $t$, the accumulated knowledge $Z_t$, and the generation rules $\Gamma$, a child
candidate is generated and evaluated as
\begin{equation}
x_{t+1}\sim
p_{\mathrm{LLM}}(\cdot\mid x_t^{p},Z_t,\Gamma),
\qquad
J_{t+1}=F(x_{t+1}),
\label{eq:llm_es_child}
\end{equation}
where $p_{\mathrm{LLM}}$ denotes the LLM-based generator and
$J_{t+1}$ is the evaluation score of the child candidate. The
evaluated child is then added to the population for subsequent
generations.

\section{Method}
\label{sec:method}

\begin{figure*}[tp]
  \centering
  \includegraphics[width=\textwidth]{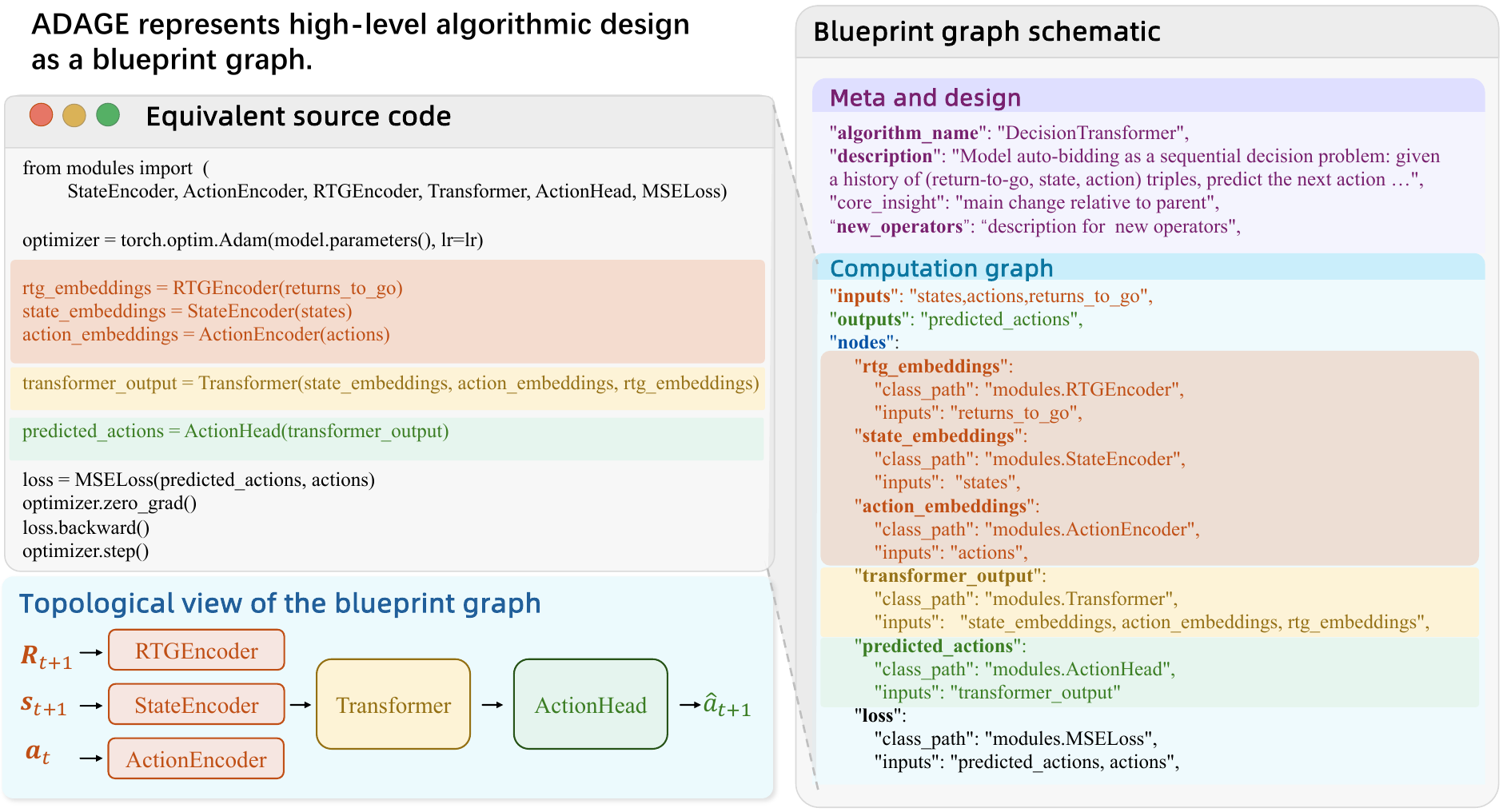}
  \caption{Illustration of the blueprint graph used in ADAGE. The left panel presents the equivalent source code and the corresponding topological view of the blueprint graph, using a Decision Transformer~\cite{chen2021dt} as an example. The right panel illustrates how the blueprint graph represents the meta-and-design information and computation graph in a structured form.}
  \label{fig:blueprint}
\end{figure*}

Figure~\ref{fig:overview} presents an overview of ADAGE, which combines
blueprint graph evolution with a Wiki knowledge base for iterative
algorithm discovery. Section~\ref{sec:state_formulation} defines the
main system components, Section~\ref{sec:evolutionary_search} describes
the evolutionary search process, and
Section~\ref{sec:wiki_knowledge_base} explains how Wiki knowledge base is
organized and maintained across generations.

\subsection{Search state formulation}
\label{sec:state_formulation}

\textbf{Blueprint graph.}  As illustrated in Figure~\ref{fig:blueprint}, each blueprint comprises
a meta-and-design description and a computation graph. The former
records the algorithm name, describes the overall design, summarizes
the key change from the parent blueprint, and defines contracts for any
new operators. The latter specifies the inputs, outputs, computational nodes, and loss
function. Each node identifies an operator by its class path and lists
its input and output keys. Its inputs come either from task-provided
data or from the outputs of earlier nodes. These input-output
relationships connect the nodes into a directed acyclic graph and
determine their execution order.

\textbf{Population $Q_t$.}
ADAGE maintains a cumulative candidate population $Q_t$ as a 
lineage tree. 
Each node is an evaluated candidate, represented by its blueprint $\mathcal{G}_i$ and its
evaluation score $J_i$, denoted by $(\mathcal{G}_i,J_i)$. The root
corresponds to the provided initial blueprint and its initial evaluation
score. Each edge records the parent--child relation between
two blueprints. Candidates that fail during instantiation, training, or
evaluation remain in the tree with $J_i=0$.

\textbf{Wiki knowledge base $W_t$.} 
At generation $t$, ADAGE maintains a Wiki knowledge base
$W_t=(o_t,\mathcal{V}_t)$, where $o_t$ is the overview of the
evolutionary search and $\mathcal{V}_t$ is the Wiki page graph
constructed up to generation $t$. The Wiki page graph $\mathcal{V}_t$ contains four types of
Wiki pages: effective pattern, failure pattern, operator insight, and
literature analysis. Each node in $\mathcal{V}_t$ represents a Wiki page containing
structured knowledge derived from a generation record or a completed
literature report. Initially, the search begins with
$o_0=\emptyset$ and $\mathcal{V}_0=\emptyset$.

\subsection{Evolutionary search}
\label{sec:evolutionary_search}

Starting from the search state $(Q_t,W_t)$, ADAGE performs one
generation through parent selection, candidate generation, and
instantiation and evaluation. The
generation rules $\Gamma$ specify the available graph operations,
blueprint constraints, operator interfaces, and task-specific
requirements.

\textbf{Parent selection.}
Before selecting a parent, ADAGE excludes candidates that failed during
instantiation, training, or evaluation, as well as those whose scores
fall below a predefined threshold. The remaining candidates form the
parent pool $U_t$. For each candidate $(\mathcal{G}_i,J_i)\in U_t$, ADAGE assigns a
selection weight $\alpha_i$ as follows:
\begin{equation}
\alpha_i
\propto
\sigma\left(\eta\widetilde{J}_i\right)
(1+q_i)^{-\gamma},
\label{eq:parent_prob}
\end{equation}
where $\widetilde{J}_i$ is the evaluation score normalized over $U_t$
using the median and median absolute deviation. For minimization
objectives, the original score is negated before normalization, so a
larger $\widetilde{J}_i$ indicates better performance.
The function $\sigma(\cdot)$ is the sigmoid function, and $q_i$ is the
number of children previously generated from $\mathcal{G}_i$.
The parameter $\eta>0$ controls the sensitivity of the weight to
candidate quality, while $\gamma\geq0$ controls the penalty for
repeatedly selecting the same candidate. The sigmoid term assigns larger weights to candidates with better
normalized scores, while $(1+q_i)^{-\gamma}$ downweights candidates
that have already produced many children. 

\textbf{Candidate generation.}
After selecting the parent blueprint $\mathcal{G}_t^p$, ADAGE
retrieves lineage-related Wiki pages $\mathcal{K}_t(\mathcal{G}_t^p)$ by collecting the pages associated
with the parent and its ancestors, together with {their outgoing one-hop neighbors}
in the Wiki page graph. These pages may contain effective patterns,
failure patterns, operator insights, or literature analyses. {ADAGE ranks candidate Wiki pages by a predefined retrieval order: pages on the selected parent lineage are prioritized by ancestor proximity, followed by outgoing one-hop neighbors ordered by page category and filename, until $K$ pages are selected:}
\begin{equation}
\mathcal{K}_t(\mathcal{G}_t^p)
=
\operatorname{TopK}_{K}
\Bigl(
\bigcup_{g\in\operatorname{Anc}(\mathcal{G}_t^p)}
\bigl[
\operatorname{Pages}(g)
\cup
\operatorname{Nbr}_{\mathcal{V}_t}
\bigl(\operatorname{Pages}(g)\bigr)
\bigr];
\mathcal{G}_t^p
\Bigr),
\label{eq:lineage_retrieval}
\end{equation}
where $\operatorname{Anc}(\mathcal{G}_t^p)$ includes the selected
parent and all its ancestors, $\operatorname{Pages}(g)$ returns the
Wiki pages associated with blueprint $g$, and
$\operatorname{Nbr}_{\mathcal{V}_t}(\cdot)$ {returns their outgoing one-hop neighbors in the Wiki page graph}. The operator
$\operatorname{TopK}_{K}(\cdot;\mathcal{G}_t^p)$ {applies the predefined retrieval order above and returns at most $K$ pages}.

Given the selected parent, generation rules, overview document, and
lineage-related Wiki pages, the blueprint agent first plans the
modification and then constructs the child blueprint. In the planning stage, it produces a
modification plan $\mathcal{M}_{t+1}$ and a web search direction
$\psi_{t+1}$:
\begin{equation}
(\mathcal{M}_{t+1},\psi_{t+1})
\sim
p_{\mathrm{plan}}
\left(
\cdot
\mid
\mathcal{G}_t^p,
o_t,
\mathcal{K}_t(\mathcal{G}_t^p),
\Gamma
\right).
\label{eq:blueprint_planning}
\end{equation}
The modification plan describes the proposed algorithmic change and
its rationale, while the web search direction is used to initiate an
asynchronous web search for the current generation.
In the construction stage, the blueprint agent applies the modification
plan to the selected parent and produces the child blueprint:
\begin{equation}
\mathcal{G}_{t+1}
\sim
p_{\mathrm{construct}}
\left(
\cdot
\mid
\mathcal{G}_t^p,
\mathcal{M}_{t+1},
\Gamma
\right).
\label{eq:blueprint_generation}
\end{equation}
This stage may add, remove, replace, or reconnect operators while
ensuring that the resulting blueprint satisfies the generation rules.
For each new operator, the meta-and-design part specifies its inputs,
outputs, and functional contract. Here,
$p_{\mathrm{plan}}$ and $p_{\mathrm{construct}}$ denote the LLM calls
used for planning and blueprint construction.

\textbf{Instantiation and evaluation.}
ADAGE first builds an executable implementation from the child
blueprint $\mathcal{G}_{t+1}$. Operators already available in the
library are loaded directly, while missing operators are implemented
by an LLM according to the contracts defined in the blueprint. The
resulting implementation is then checked for errors in graph structure,
operator interfaces, tensor dimensions, and training configuration. If validation fails, the blueprint and validation errors are passed to
an LLM-based repair step. The repaired blueprint is used to rebuild the
executable implementation. This process
continues until validation succeeds or the repair limit is reached.
The validated implementation is then trained and evaluated to obtain
the evaluation score $J_{t+1}$ and the task-specific metrics
$\mathbf{m}_{t+1}$. If instantiation, training, or evaluation fails,
the candidate is assigned $J_{t+1}=0$, unavailable metrics are left
empty, and the corresponding error information is retained. Each
generated candidate is added to the population:
\begin{equation}
Q_{t+1}
=
Q_t\cup\{(\mathcal{G}_{t+1},J_{t+1})\}.
\label{eq:population_update}
\end{equation}

At the end of this stage, ADAGE stores the resulting outcome as a
generation record:
\begin{equation}
\chi_{t+1}
=
\left\langle
id_{t+1},
par_{t+1},
\mathcal{G}_{t+1},
J_{t+1},
\mathbf{m}_{t+1},
err_{t+1}
\right\rangle.
\label{eq:generation_record}
\end{equation}
where $id_{t+1}$ is the generation identifier, $par_{t+1}$ identifies
the selected parent blueprint, $\mathcal{G}_{t+1}$ is the child
blueprint, and $err_{t+1}$ records errors returned during
instantiation, training, or evaluation.

\subsection{Wiki knowledge base maintenance}
\label{sec:wiki_knowledge_base}

ADAGE maintains the Wiki knowledge base through two modules:
Wiki page compilation and overview document update. Wiki page
compilation transforms generation records and completed literature
reports into structured Wiki pages while establishing links to related
pages. Every $K_{\mathrm{ov}}$ generations, the overview updater
generates a new overview from the previous overview and the cached
pages.

\textbf{Wiki page compilation.}
Wiki page compilation is the LLM-based process of transforming
generation records and completed literature reports into structured,
interconnected Wiki pages. Given the generation record $\chi_{t+1}$, ADAGE first scans the pages
stored in Wiki page graph $\mathcal{V}_t$ and constructs a lightweight index containing
their titles and page types. Let $\mathcal{H}_{t+1}$ denote the
completed but unprocessed literature reports available at this
generation. The Wiki compiler jointly generates new pages and their
links as
\begin{equation}
\mathcal{B}_{t+1}
\sim
p_{\mathrm{compiler}}
\left(
\cdot
\mid
\chi_{t+1},
\operatorname{Index}(\mathcal{V}_t),
\mathcal{H}_{t+1}
\right),
\label{eq:wiki_compilation}
\end{equation}
where $\mathcal{B}_{t+1}$ contains the newly compiled Wiki pages
together with their links to related pages. The compiler $p_{\mathrm{compiler}}$ may produce four page types: effective pattern,
failure pattern, operator insight, and literature analysis. The first three types are derived from
$\chi_{t+1}$, while literature analysis pages are generated from
$\mathcal{H}_{t+1}$. During the same compilation step, every new page is linked to related
Wiki pages identified from the page index.
The Wiki page graph is updated as
$
\mathcal{V}_{t+1}
=
\mathcal{V}_t
\oplus
\mathcal{B}_{t+1},
\label{eq:wiki_graph_update}
$
where $\oplus$ inserts both the newly generated pages and their links
into the Wiki page graph.

\textbf{Overview document update.}
At generation $t$, the newly compiled Wiki pages $\mathcal{B}_t$ are
added to the cached pages. When
$t \equiv 0 \pmod{K_{\mathrm{ov}}}$, the cached pages $
\bigcup_{\ell=t-K_{\mathrm{ov}}+1}^{t}\mathcal{B}_{\ell}
$ contain all Wiki
pages compiled since the previous update.
The overview updater $p_{\mathrm{overview}}$ then generates a new
overview from the previous overview and the cached pages
\begin{equation}
o_t
\sim
p_{\mathrm{overview}}
\left(
\cdot
\mid
o_{t-K_{\mathrm{ov}}},
\bigcup_{\ell=t-K_{\mathrm{ov}}+1}^{t}
\mathcal{B}_{\ell}
\right).
\label{eq:overview_update}
\end{equation} 
The overview remains unchanged between consecutive updates.

As illustrated in Figure~\ref{fig:overview} (d), the overview is organized
into three parts. Run-level diagnostics describe the overall search
trends, exploration balance, and promising directions. Reusable
knowledge consolidates effective patterns, failure patterns, and
operator insights, while relevant literature summarizes findings from
completed literature searches. The Wiki page graph retains detailed
knowledge from individual generations, whereas the overview provides a
compact summary for subsequent candidate generation.

\section{Experiments}
\label{sec:experiments}

We organize the experiments around four research questions concerning
task performance, component contributions, token efficiency, and
knowledge transfer:
\begin{itemize}
    \item \textbf{RQ1:} Can ADAGE discover stronger algorithms across different auto-bidding tasks?
    \item \textbf{RQ2:} Do blueprint graph evolution and the Wiki knowledge base each improve the discovered bidding policy?
    \item \textbf{RQ3:} Does the blueprint graph representation reduce token usage during candidate generation relative to code-level evolution?
    \item \textbf{RQ4:} Can a Wiki knowledge base warm start improve search in an unseen bidding environment?
\end{itemize}

\textbf{Experimental setup.} 
All LLM-based components in ADAGE use a locally deployed
gpt-oss-120b model~\cite{openai2025gptoss}. Each evolutionary run
consists of 100 generations, with one child candidate generated and
evaluated in each generation~\cite{lange2025shinkaevolve}. For each task, all automated discovery
methods use the same initial algorithm, evaluator, candidate evaluation
budget, and LLM configuration. We perform three independent runs for
each method. The task evaluator assigns an evaluation score to every
generated candidate. {For task-performance comparisons, we report the best score among the highest-scoring candidates from the three independent runs.} The best results in each
table are shown in bold. 
Full implementation details are provided in
Appendix~\ref{app:implementation}.

\subsection{Task performance (RQ1)}

We evaluate ADAGE on two auto-bidding benchmarks with different
objectives. For bidding policy optimization, we follow the AIGB-Pearl~\cite{aigb_pearl} and use Decision Transformer (DT) as the
initial blueprint. For bidding environment modeling, we follow
Bid2X~\cite{bid2x} and use {an} MLP as the initial
blueprint. The DT and MLP baseline results are taken from the
corresponding studies\cite{aigb_pearl,bid2x}. {The rows labeled Initial report} our reproduced results for
DT on the bidding policy benchmark and for MLP on the environment
modeling benchmark under the same experimental settings.

\setlength{\tabcolsep}{4pt}
\begin{table}[htbp!]
    \centering
    \caption{Overall GMV in the bidding policy experiment.}
    \footnotesize
    \vspace{-2mm}
    \resizebox{\columnwidth}{!}{%
    \begin{tabular}{c|cccc|c}
    \toprule
    \textbf{Method} & \textbf{1.5k} & \textbf{2.0k} & \textbf{2.5k} & \textbf{3.0k} & \textbf{Total} \\
    \midrule
    USCB$^{\dagger}$~\cite{he2021unified} & 454.25 & 482.67 & 497.66 & 500.6 & 1935.18 \\
    BCQ$^{\dagger}$~\cite{fujimoto2019bcq} & 454.72 & 483.5 & 498.77 & 501.86 & 1938.85 \\
    CQL$^{\dagger}$~\cite{kumar2020cql} & 461.82 & 475.78 & 481.37 & 491.36 & 1910.33 \\
    IQL$^{\dagger}$~\cite{kostrikov2022iql} & 456.8 & 486.56 & 518.27 & 549.19 & 2010.82 \\
    MORL$^{\dagger}$~\cite{mou2025morl} & 468.49 & 488.12 & 511.93 & 553.91 & 2022.45 \\
    MOPO$^{\dagger}$~\cite{yu2020mopo} & 470.38 & 489.27 & 523.91 & 549.01 & 2032.57 \\
    DT$^{\dagger}$~\cite{chen2021dt} & 477.39 & 507.3 & 527.88 & 550.66 & 2063.23 \\
    DiffBid$^{\dagger}$~\cite{guo2024diffbid} & 480.76 & 511.17 & 531.29 & 556.32 & 2079.54 \\
    AIGB-Pearl$^{\dagger}$~\cite{aigb_pearl} & 502.98 & 521.84 & 545.03 & 574.17 & 2144.02 \\
    \midrule
    AlphaEvolve~\cite{alphaevolve} & 505.67 & \textbf{529.44} & 539.15 & 559.06 & 2133.32 \\
    ShinkaEvolve~\cite{lange2025shinkaevolve} & 509.21 & 524.68 & 546.25 & 559.09 & 2139.23 \\
    AdaEvolve~\cite{cemri2026adaevolve} & \textbf{510.66} & 528.38 & 549.46 & 558.41 & 2146.91 \\
    \midrule
    \revision{Initial} & 491.94 & 498.49 & 502.34 & 497.18 & 1989.95 \\
    \revision{ADAGE} & 510.26 & 521.84 & \textbf{583.55} & \textbf{594.18} & \textbf{2209.83} \\
    \revision{$\Delta$ vs.\ Initial} & +3.72\% & +4.68\% & +16.17\% & +19.51\% & +11.05\% \\
    \bottomrule
    \end{tabular}}
    \vspace{1mm}
    \parbox{\columnwidth}{\footnotesize
    $^{\dagger}$ Results are taken from
    AIGB-Pearl~\cite{aigb_pearl}. \revision{$\Delta$ denotes the relative change from Initial.}} 
    \label{tab:main_exp_sim}
    \vspace{-5pt} 
\end{table}

\textbf{Bidding policy benchmark.} The bidding policy benchmark uses an offline advertising simulator consistent with prior auto-bidding research~\cite{mou2022sustainable,guo2024diffbid,aigb_pearl}. The simulator contains 30 advertisers evaluated at four budget levels: 1.5k, 2.0k, 2.5k, and 3.0k. Candidate policies are trained on 5,000 offline trajectories generated by 20 advertisers. The evaluator sums GMV across the four budget levels, and ADAGE maximizes this total. Appendix~\ref{app:aigb_setting} provides the simulator configuration and evaluation hyperparameters.

\textbf{Bidding policy baselines.}
We compare ADAGE with representative bidding policy methods, including
DT~\cite{chen2021dt}, DiffBid~\cite{guo2024diffbid}, and
AIGB-Pearl~\cite{aigb_pearl}. We also include the RL auto-bidding
method USCB~\cite{he2021unified} and several offline RL methods. The
offline RL baselines include the model-free methods
BCQ~\cite{fujimoto2019bcq}, CQL~\cite{kumar2020cql}, and
IQL~\cite{kostrikov2022iql}, and the model-based methods
MOPO~\cite{yu2020mopo} and MORL~\cite{mou2025morl}. In addition, we compare ADAGE with the automated algorithm discovery
methods AlphaEvolve~\cite{alphaevolve},
ShinkaEvolve~\cite{lange2025shinkaevolve}, and
AdaEvolve~\cite{cemri2026adaevolve}, using the same evaluator and
candidate evaluation budget. For each method, we report the best result
over three independent runs.

\begin{figure}[htbp]
  \centering
  \includegraphics[width=0.45\textwidth]{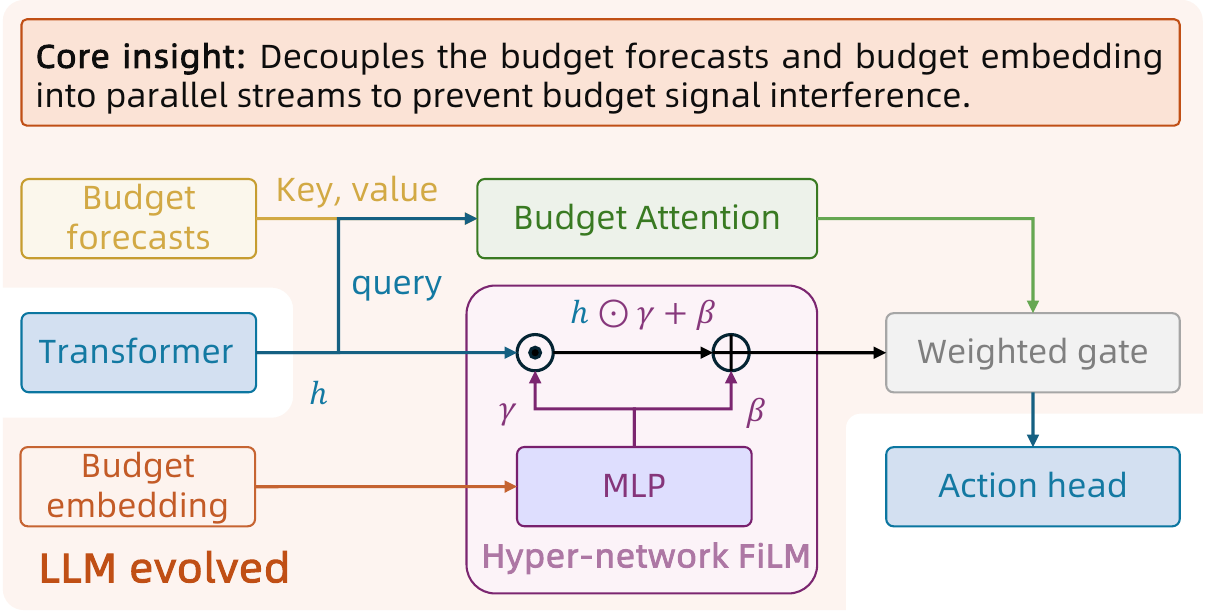}
  \caption{The core module of the best discovered policy.} 
  \label{fig:toy_example}
\end{figure}

\textbf{Bidding policy results.}
As shown in Table~\ref{tab:main_exp_sim}, {ADAGE} achieves the
highest total GMV of 2209.83, outperforming
AIGB-Pearl~\cite{aigb_pearl} and
AdaEvolve~\cite{cemri2026adaevolve} by 3.07\% and 2.93\%,
respectively. Compared with the initial DT
blueprint, the best discovered policy improves total GMV by 11.05\%.
The improvement is particularly pronounced under the larger budget
settings, reaching 16.17\% at 2.5k and 19.51\% at 3.0k. To enable this, as Figure~\ref{fig:toy_example} shows, the best policy avoids feature interference by routing the two budget signals through separate pathways. The budget forecasts are handled by an Attention module, while the budget embedding is processed by a feature-wise linear modulation (FiLM) layer. These parallel streams are then merged via a weighted gate. See Appendix \ref{app:Bidding_evolutionary_trajectory} for the  evolutionary trajectory.

\textbf{Environment modeling benchmark.} The environment model predicts three next-step variables: cost, reward,
and win count, based on the current campaign context and historical
bidding trajectories. We use the Bid2X benchmark~\cite{bid2x}, which
contains eight real-world advertising datasets from Taobao, with
132.7 million bidding records and 3.1 million trajectories. These
datasets cover multiple bidding strategies, including BCB and
TargetROAS, as well as advertisers with different budget levels. Each
dataset is split equally into training, validation, and test sets. For
each target variable, the evaluator computes the average MAE across the
eight datasets, and the sum of the three average MAEs serves as the
minimization objective. Additional settings are provided in
Appendix~\ref{app:bid2x_setting}.

\begin{table}[htbp]
  \centering
  \caption{MAE across eight datasets for three target variables. }
  \vspace{-2mm}
  \footnotesize
  \setlength{\tabcolsep}{1pt}
    \begin{tabular*}{\linewidth}{@{\extracolsep{\fill}}llcccccccc@{}}
    \toprule
          & Dataset & BCB & TR & BS & BM & BL & D6 & D12 & D18 \\
    \midrule
    \multirow{11}{*}{\rotatebox{90}{\textbf{Cost}}}                &               DLF$^{\dagger}$~\cite{ren2019landscape}               &  177  &  338  &  189  &  1317  &  7131  &  386  &  266  &  233 \\
                         &               ADM$^{\dagger}$~\cite{li2022arbitrary}               &  164  &  279  &  188  &  1223  &  8493  &  357  &  250  &  202 \\
                         &               MMP$^{\dagger}$~\cite{bid2x}               &  165  &  258  &  200  &  1521  &  11211  &  218  &  151  &  131 \\
                         &               MLP$^{\dagger}$~\cite{bid2x}               &  158  &  224  &  184  &  976  &  8428  &  199  &  139  &  120 \\
                         &               iTransformer$^{\dagger}$~\cite{liu2024itransformer}               &  184  &  269  &  208  &  1224  &  7708  &  243  &  166  &  133 \\
                         &               NST$^{\dagger}$~\cite{liu2022nst}               &  162  &  235  &  186  &  1058  &  8222  &  208  &  150  &  121 \\
                         &               Informer$^{\dagger}$~\cite{zhou2021informer}               &  159  &  239  &  181  &  1066  &  7953  &  209  &  145  &  121 \\
                         &               Bid2X$^{\dagger}$~\cite{bid2x}               &  122  &  172  &  148  &  752  &  4170  &  159  &  109  &  89 \\
    \cmidrule{2-10}
          & \revision{Initial} & 155 & 216 & 177 & 953 & 6607 & 183 & 135 & 116 \\
          & \revision{ADAGE} & \textbf{56} & \textbf{83} & \textbf{67} & \textbf{342} & \textbf{2328} & \textbf{73} & \textbf{47} & \textbf{44} \\
          & \revision{$\Delta$ vs.\ Initial} & -64\% & -62\% & -62\% & -64\% & -65\% & -60\% & -65\% & -62\% \\
    \midrule
    \multirow{11}{*}{\rotatebox{90}{\textbf{Reward}}}                &               DLF$^{\dagger}$~\cite{ren2019landscape}               &  8  &  13  &  16  &  64  &  282  &  40  &  25  &  17 \\
                       &               ADM$^{\dagger}$~\cite{li2022arbitrary}               &  8  &  12  &  16  &  52  &  296  &  31  &  21  &  14 \\
                         &               MMP$^{\dagger}$~\cite{bid2x}               &  8  &  13  &  10  &  49  &  653  &  11  &  8  &  6 \\
                         &               MLP$^{\dagger}$~\cite{bid2x}               &  8  &  11  &  10  &  42  &  295  &  10  &  7  &  5 \\
                         &               iTransformer$^{\dagger}$~\cite{liu2024itransformer}               &  8  &  12  &  10  &  47  &  255  &  11  &  7  &  5 \\
                         &               NST$^{\dagger}$~\cite{liu2022nst}               &  8  &  11  &  10  &  44  &  249  &  11  &  8  &  5 \\
                         &               Informer$^{\dagger}$~\cite{zhou2021informer}               &  8  &  12  &  10  &  43  &  296  &  10  &  7  &  5 \\
                         &               Bid2X$^{\dagger}$~\cite{bid2x}               &  6  &  9  &  8  &  32  &  170  &  8  &  6  &  4 \\
    \cmidrule{2-10}
          & \revision{Initial} & 10 & 14 & 11 & 69 & 387 & 11 & 9 & 7 \\
          & \revision{ADAGE} & \textbf{4} & \textbf{6} & \textbf{5} & \textbf{28} & \textbf{132} & \textbf{5} & \textbf{4} & \textbf{3} \\
          & \revision{$\Delta$ vs.\ Initial} & -56\% & -56\% & -52\% & -60\% & -66\% & -52\% & -56\% & -55\% \\
    \midrule
    \multirow{11}{*}{\rotatebox{90}{\textbf{Win count}}}           &               DLF$^{\dagger}$~\cite{ren2019landscape}               &  22  &  29  &  52  &  122  &  476  &  71  &  46  &  35 \\
                       &               ADM$^{\dagger}$~\cite{li2022arbitrary}               &  20  &  25  &  49  &  88  &  510  &  47  &  36  &  29 \\
                         &               MMP$^{\dagger}$~\cite{bid2x}               &  20  &  24  &  25  &  94  &  862  &  24  &  18  &  17 \\
                         &               MLP$^{\dagger}$~\cite{bid2x}               &  18  &  21  &  23  &  75  &  303  &  23  &  16  &  17 \\
                         &               iTransformer$^{\dagger}$~\cite{liu2024itransformer}               &  22  &  25  &  27  &  92  &  290  &  26  &  20  &  18 \\
                         &               NST$^{\dagger}$~\cite{liu2022nst}               &  19  &  22  &  24  &  81  &  316  &  23  &  17  &  16 \\
                         &               Informer$^{\dagger}$~\cite{zhou2021informer}               &  19  &  23  &  24  &  82  &  314  &  23  &  17  &  16 \\
                         &               Bid2X$^{\dagger}$~\cite{bid2x}               &  12  &  13  &  14  &  47  &  \textbf{152}  &  14  &  \textbf{10}  &  9 \\
    \cmidrule{2-10}
          & \revision{Initial} & 24 & 28 & 29 & 90 & 390 & 25 & 21 & 18 \\
          & \revision{ADAGE} & \textbf{11} & \textbf{12} & \textbf{13} & \textbf{44} & 156 & \textbf{13} & \textbf{10} & \textbf{8} \\
          & \revision{$\Delta$ vs.\ Initial} & -53\% & -58\% & -56\% & -51\% & -60\% & -48\% & -53\% & -55\% \\
    \bottomrule
    \end{tabular*}%
   \label{tab:main}%
   \vspace{1mm}
    \parbox{\columnwidth}{\footnotesize
    $^{\dagger}$ Results are taken from Bid2X~\cite{bid2x}. {MAEs are rounded; $\Delta$ uses unrounded values.}}
\end{table}

\begin{table}[htbp]
    \centering
    \caption{Ablation study of ADAGE {(mean $\pm$ std.)}.}
    \label{tab:ablation}
    \footnotesize 
    \begin{tabular*}{\linewidth}{@{\extracolsep{\fill}}lccc@{}}
        \toprule
        \textbf{Budget} & \textbf{Code-level ADAGE} & \textbf{Meta-summary ADAGE} & \textbf{ADAGE} \\
        \midrule
        1.5k  & 489.44 $\pm$ 4.16 & 490.08 $\pm$ 6.13 & \textbf{497.40 $\pm$ 11.26} \\
        2.0k  & 501.77 $\pm$ 6.02 & 512.07 $\pm$ 6.28 & \textbf{515.79 $\pm$ 5.47} \\
        2.5k  & 522.82 $\pm$ 6.63 & 553.36 $\pm$ 7.29 & \textbf{575.05 $\pm$ 7.40} \\
        3.0k  & 530.28 $\pm$ 3.22 & 564.45 $\pm$ 11.74 & \textbf{581.47 $\pm$ 13.07} \\
        \midrule
        \textbf{Total}  & 2044.31 $\pm$ 20.03 & 2119.96 $\pm$ 31.44 & \textbf{2169.71 $\pm$ 37.20} \\
        \bottomrule
    \end{tabular*}
\end{table}

\begin{table*}[t!]
\caption{Knowledge transfer to AuctionNet \revision{through overview initialization from the three ADAGE bidding-policy runs}.}

\setlength\tabcolsep{6pt}
\renewcommand{\arraystretch}{1.2}
\resizebox{\linewidth}{!}{
\begin{tabular}{cc|ccccccc|ccc}
\toprule
AuctionNet              &             & USCB$^{\dagger}$~\cite{he2021unified} & CQL$^{\dagger}$~\cite{kumar2020cql} & IQL$^{\dagger}$~\cite{kostrikov2022iql} & BCQ$^{\dagger}$~\cite{fujimoto2019bcq} & DT$^{\dagger}$~\cite{chen2021dt} & DiffBid$^{\dagger}$~\cite{guo2024diffbid} & LBM$^{\dagger}$~\cite{li2026lbm} & \revision{Initial} & w/o warm start & w/ warm start \\
\midrule
\multirow{2}{*}{Dense}  & Conversions ($\uparrow$) & 267 & 336 & 322 & 321 & 364 & 316 & \textbf{382} & 352.1 & 378.6$\pm$2.2 & 381.0$\pm$0.6 \\
                        & Score ($\uparrow$)      & 157 & 171 & 281 & 270 & 329 & 214 & 348 & 332.1 & 353.8$\pm$2.0 & \textbf{357.0}$\pm$3.2 \\
\midrule
\multirow{2}{*}{Sparse} & Conversions ($\uparrow$)& 28.5 & 30.2 & 36.0 & 31.1 & 31.3 & 31.3 & \textbf{38.5} & 35.9 & 37.6$\pm$0.5 & 37.9$\pm$0.1 \\
                        & Score ($\uparrow$)      & 17.5 & 22.2 & 30.0 & 30.5 & 29.6 & 23.1 & 33.4 & 29.7 & 33.1$\pm$1.1 & \textbf{33.8}$\pm$0.4 \\
\bottomrule
\end{tabular}}
\label{tab:comp_all}
\par\vspace{-1mm}
\noindent\parbox{\textwidth}{\footnotesize
$^{\dagger}$ Results are taken from
LBM~\cite{li2026lbm}.}
\vspace{-5mm}
\end{table*}

\textbf{Environment modeling baselines.} We compare ADAGE with landscape forecasting methods (DLF~\cite{ren2019landscape} and ADM~\cite{li2022arbitrary}), variable-based methods (MMP, MLP, and iTransformer~\cite{liu2024itransformer}), and temporal methods (NST~\cite{liu2022nst} and Informer~\cite{zhou2021informer}). Bid2X~\cite{bid2x} is the task-specific foundation model. Appendix~\ref{app:bid2x_setting} provides the baseline configurations and implementation settings.

\textbf{Environment modeling results.}
As shown in Table~\ref{tab:main}, {ADAGE} achieves lower MAE than
Bid2X~\cite{bid2x} in 22 of the 24 dataset-target comparisons,
matches it in one, and performs slightly worse in one. The
macro-averaged relative MAE reduction across all 24 comparisons is
28.3\%.
Compared with the initial MLP blueprint, the best discovered model
reduces MAE in every dataset-target comparison, with reductions ranging
from 48\% to 66\%. The model uses a shared temporal representation with
target-specific prediction heads, allowing temporal features to be
shared across the three targets while producing separate predictions
for cost, reward, and win count. See Appendix \ref{app:Environment_evolutionary_trajectory} for the complete evolutionary trajectory.

\subsection{Ablation study (RQ2)}

We conduct an ablation study on the bidding policy benchmark to examine
the contributions of the blueprint graph representation and the Wiki
knowledge base. We compare ADAGE with two variants, modifying one
component at a time while leaving the rest of the framework unchanged.
Code-level ADAGE replaces blueprint graph evolution with direct source
code generation. Meta-summary ADAGE
retains blueprint graph evolution but replaces the Wiki knowledge base
with a meta-summary~\cite{lange2025shinkaevolve}.
The meta-summary is periodically updated from recent candidate
evaluations and provides global insights and implementation
recommendations for subsequent generations.
As shown in Table~\ref{tab:ablation}, ADAGE achieves the highest
mean total GMV of 2169.71, compared with 2044.31 for Code-level ADAGE
and 2119.96 for Meta-summary ADAGE. Both variants perform worse than
ADAGE across all budget settings. The larger decrease for
Code-level ADAGE highlights the contribution of the blueprint graph
representation, while the gap between Meta-summary ADAGE and 
ADAGE suggests that the Wiki knowledge base supports more effective
knowledge accumulation than periodically summarizing.

\subsection{Token usage per generated candidate (RQ3)}

\begin{figure}[htbp]
    \centering
    \includegraphics[viewport=0 0 1000.95938 567.776875,width=0.88\linewidth]{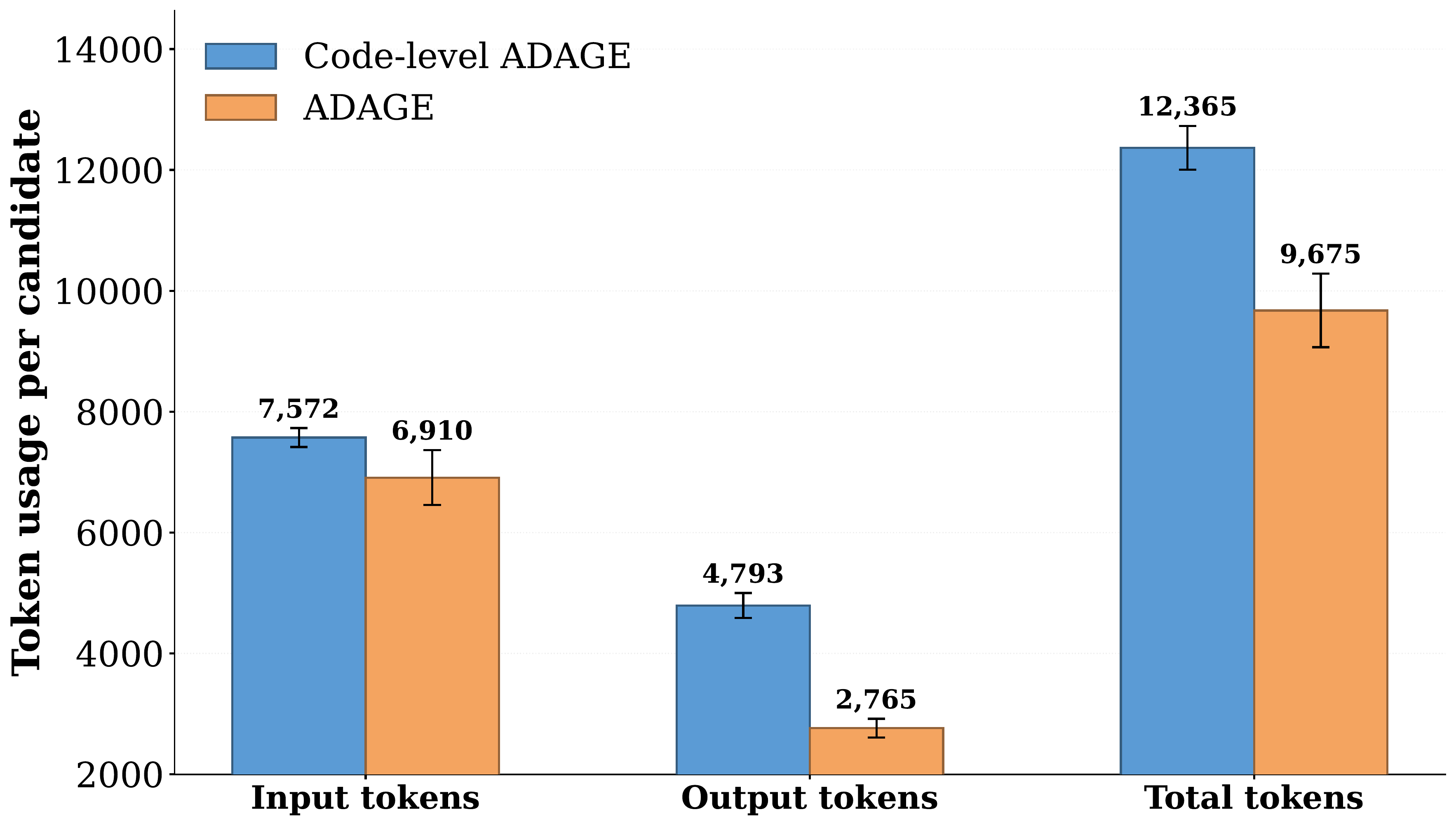}
    \caption{Average input, output, and total token usage per generated candidate for ADAGE and Code-level ADAGE. Error bars denote standard deviation across three runs.}
    \Description{Bar chart comparing the average input, output, and total token usage per generated candidate for ADAGE and Code-level ADAGE, with error bars showing standard deviation across three runs.}
    \label{fig:token_usage}
\end{figure}

\textbf{Measurement.}
We compare ADAGE with Code-level ADAGE under identical experimental
settings, with candidate representation as the only difference. For
each run, we average the input, output, and total token usage over all
generated candidates. Figure~\ref{fig:token_usage} reports the mean and
standard deviation of these averages.

\begin{figure}[t!]
    \centering
    \includegraphics[viewport=0 0 1194.85805 617.68125,width=0.91\linewidth]{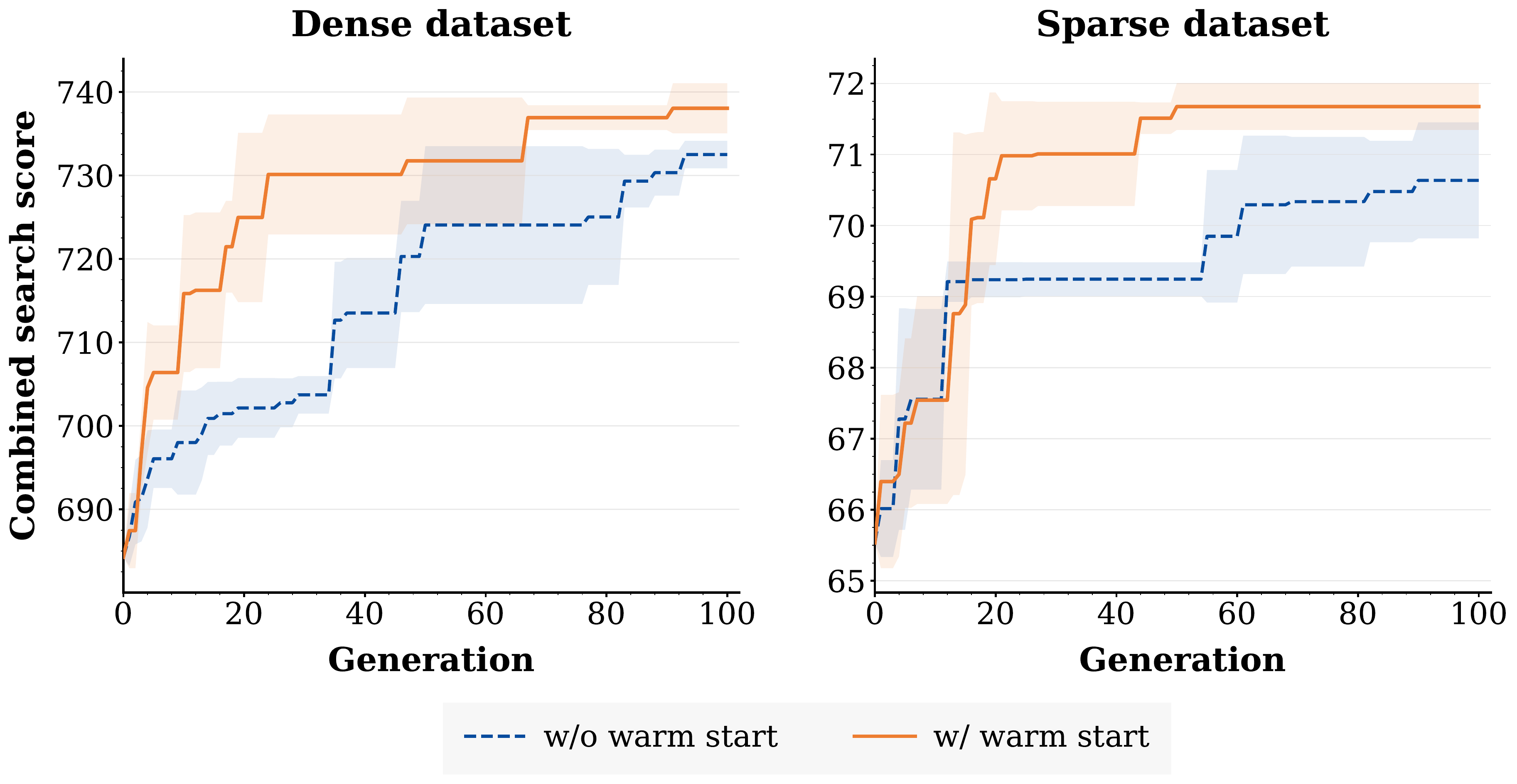}
    \caption{Learning curves with and without \revision{overview warm start} on AuctionNet. Shaded bands denote standard deviation over three independent runs.}
    \Description{Learning curves comparing ADAGE with and without overview warm start in the dense and sparse AuctionNet settings.}
    \label{fig:wiki_ablation}
\end{figure}

\textbf{Token efficiency.}
ADAGE uses an average of 6,910 input tokens and 2,765 output tokens per
candidate, compared with 7,572 input tokens and 4,793 output tokens for
Code-level ADAGE. Input and output token usage are reduced by 8.7\% and
42.3\%, respectively, resulting in a 21.8\% reduction in total token
usage, from 12,365 to 9,675 tokens per candidate.
Input token usage remains similar across the two methods because both receive the same task description and search context. The larger
reduction in output tokens mainly arises during candidate generation. In Code-level ADAGE, each algorithmic change must be expressed in source
code, together with the implementation details required to produce an
executable candidate. In contrast, ADAGE represents the algorithmic
design and computational structure directly in a blueprint graph,
requiring fewer implementation details during candidate generation and
therefore fewer output tokens.

\subsection{Wiki knowledge transfer to an unseen environment (RQ4)} 

\textbf{Wiki knowledge base transfer setup.}  
We evaluate whether knowledge accumulated in one bidding environment can
support algorithm discovery in a new environment. Specifically, we
transfer \revision{a summary of the final overview documents from the three bidding-policy runs in Table~\ref{tab:main_exp_sim}} to
AuctionNet~\cite{su2024auctionnet}, a previously unseen bidding
environment derived from a real-world Alibaba advertising platform.
Each dense or sparse dataset contains 9,987 delivery periods with
48 advertisers per period, yielding 479,376 advertiser-level bidding
trajectories. Each trajectory spans 48 decision intervals.
We compare two overview initialization settings, denoted as “w/ warm start” and
“w/o warm start”. Both settings use a DT \cite{chen2021dt} as the initial blueprint,
whose performance is reported as {Initial}. In the “w/ warm start”
setting, ADAGE summarizes the final overview documents from \revision{the three bidding-policy runs in Table~\ref{tab:main_exp_sim}} and uses the resulting summary as the initial overview
document for the AuctionNet search. In the “w/o warm start”
setting, ADAGE begins the search with an empty overview document. The
two settings differ only in the initial overview and otherwise use the
same evolutionary search configuration.  
We adopt two evaluation metrics used in
LBM~\cite{li2026lbm}: conversions and score. Conversions measure the
number of successful conversions, while score reflects conversion
performance together with violations of the cost-per-action constraint.
For evolutionary search, we define the combined search score as the sum
of conversions and score. Additional experimental settings
are provided in Appendix~\ref{app:auctionnet_setting}.

\textbf{Wiki knowledge base transfer results.}
Figure~\ref{fig:wiki_ablation} shows that the evolved performance score
increases more rapidly with “w/ warm start” during the early
generations in both the dense and sparse datasets. The final score
is also higher with “w/ warm start”. As reported in
Table~\ref{tab:comp_all}, the score increases from 353.8 to 357.0 in the
dense environment and from 33.1 to 33.8 in the sparse environment. These results show that initializing the overview with knowledge
summarized from previous runs improves early search performance and
leads to a higher final score.

\subsection{\revision{Online A/B Test}}
\label{sec:online_evaluation}

\revision{To validate ADAGE in a real-world bidding setting, we evaluate the discovered policy through an online A/B test on a leading e-commerce advertising platform. The test lasts 11 days and covers approximately one million transactions per group. Compared with the control policy, the discovered policy increases ROI by 3.25\% and GMV by 6.67\%. Following the test, the policy has been deployed to 100\% of production traffic.}

\section{Conclusion}

We present ADAGE, an LLM-driven evolutionary framework for automated
algorithm discovery in auto-bidding. ADAGE represents each candidate as
a blueprint graph, enabling LLMs to modify its algorithmic design and
computational structure without directly editing source code. As the
search progresses, the Wiki knowledge base compiles generation records
and literature reports into structured Wiki pages and connects
semantically related pages to form reusable knowledge for subsequent
candidate generation. Across two core auto-bidding tasks, the best
discovered bidding policy improves GMV by 3.1\% over the task-specific
baseline, and the best environment model reduces MAE by 28.3\%.
\revision{An 11-day online A/B test further achieves a 3.25\% increase in ROI and a 6.67\% increase in GMV.}
However, ADAGE currently
relies on a fixed parent-selection scheme and well-defined numerical
objectives, which limits adaptive control of the search process and its
applicability to less quantifiable tasks. Future work could explore
adaptive selection strategies and more flexible evaluation mechanisms. 

\begin{acks}
This work was supported in part by the National Natural Science Foundation of China
under Grant 62293541 and in part by the Beijing Nova Program under Grant 20240484514.
It was supported by Alibaba Group through the Alibaba Innovative Research Program.
This work was also supported by the Zhongguancun Academy (Grant No.~C20250508).
\end{acks}

\bibliographystyle{ACM-Reference-Format}
\bibliography{adage-refs}

\appendix
\section*{Appendix}
\input{appendix_artifacts/appendix.tex}

\end{document}

%% file: appendix_artifacts/appendix.tex
\section{Evolutionary Search Trajectories}
\label{app:evolutionary_trajectory}

\begin{figure}[htbp]
  \centering
  \includegraphics[width=0.45\textwidth]{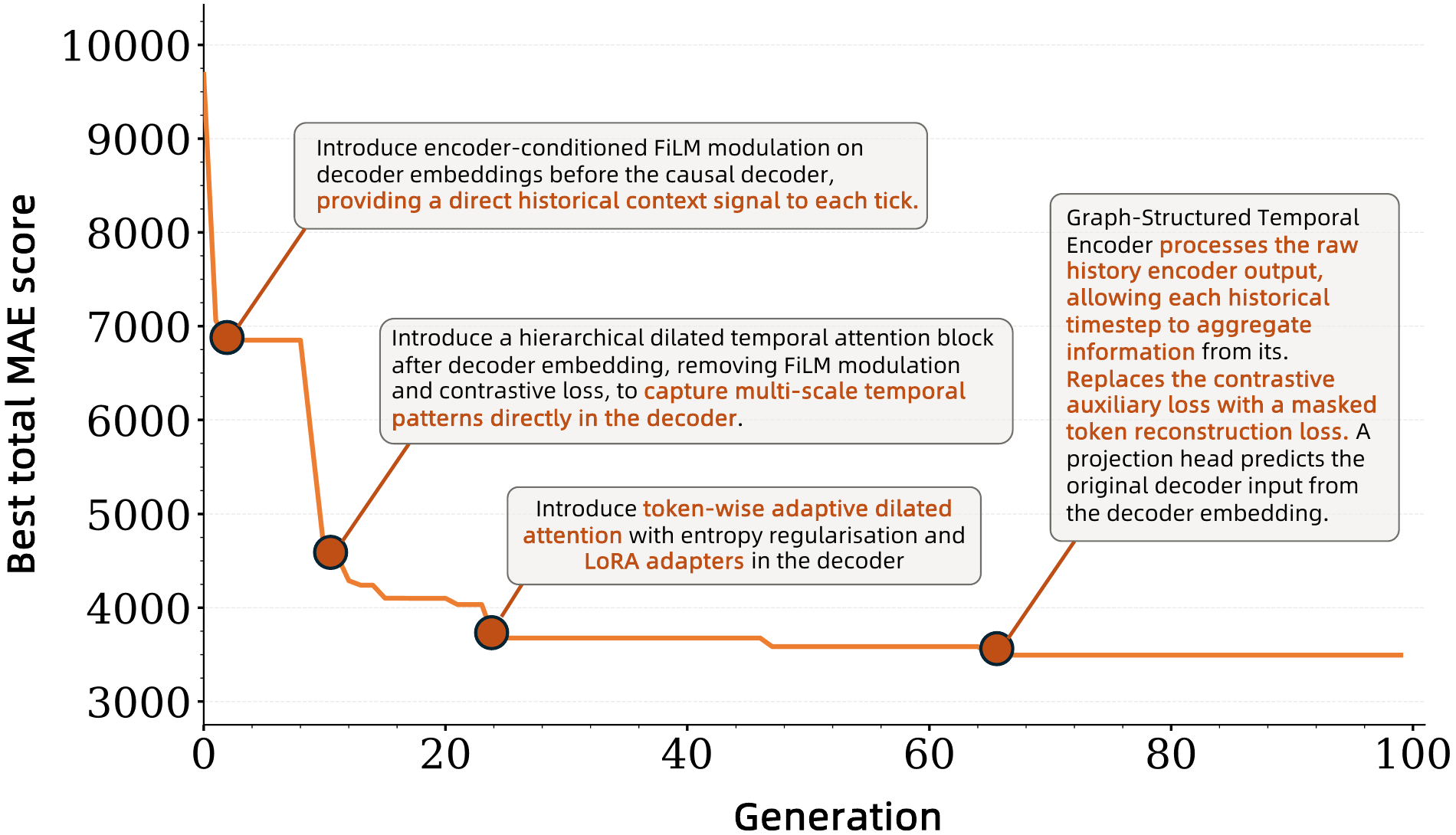}
  \caption{Environment modeling search trajectory. The curve shows the
  lowest aggregate MAE achieved up to each generation, and the callouts
  highlight representative blueprint revisions that establish new best
  results.}
  \Description{The running-lowest aggregate MAE over 100 generations.
  Representative improvements introduce encoder-conditioned FiLM,
  hierarchical and adaptive dilated attention, graph-structured temporal
  encoding, and masked reconstruction.}
  \label{fig:bid2x_evolve}
\end{figure}

Figures~\ref{fig:bid_evolve} and~\ref{fig:bid2x_evolve} illustrate the
evolutionary trajectories on the two benchmarks. Each curve shows the
best objective value achieved up to a given generation. A plateau
indicates that no candidate generated during that period improves upon
the current best. The callouts highlight representative blueprint
revisions that establish new best results.

\subsection{Bidding Policy Optimization}
\label{app:Bidding_evolutionary_trajectory}

\begin{figure}[htbp]
  \centering
   \includegraphics[width=0.45\textwidth]{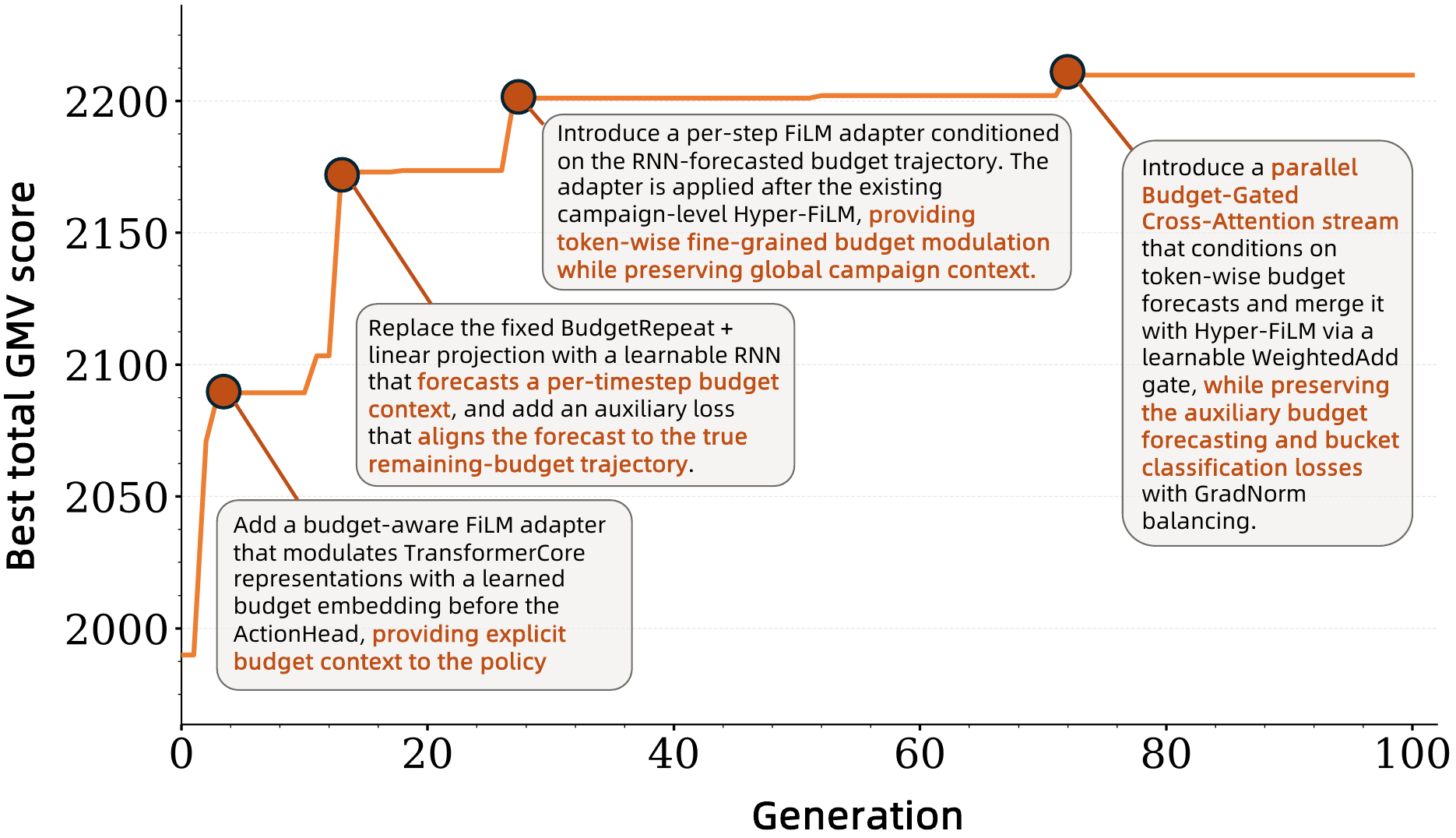}
  \caption{Bidding policy search trajectory. The curve shows the highest
  total GMV achieved up to each generation, and the callouts highlight
  representative blueprint revisions that establish new best results.}
  \label{fig:bid_evolve}
\end{figure}

As shown in Figure~\ref{fig:bid_evolve}, total GMV improves through
several distinct revisions. The search first introduces a budget-aware
FiLM adapter that explicitly conditions the policy on the remaining
budget. Subsequent revisions replace this static signal with a recurrent
forecast of the future budget trajectory and use the forecast to
condition individual timesteps. The final highlighted revision adds a
parallel budget-gated cross-attention stream and combines it with the
existing campaign-level conditioning. The resulting designs progressively
move from a single budget signal toward complementary representations of
campaign context and temporal budget pacing.

\subsection{Environment Modeling}
\label{app:Environment_evolutionary_trajectory}

For environment modeling, the search objective is the sum of the mean
MAEs for cost, reward, and win count across eight datasets, with lower
values indicating better performance. The highlighted blueprints first
introduce encoder-conditioned FiLM to provide the decoder with historical
context. Later revisions add hierarchical and adaptive dilated attention
to capture temporal patterns at multiple scales. The final highlighted
revision restructures the historical representation using a
graph-structured temporal encoder and introduces masked reconstruction.
These revisions progressively improve the representation of historical
auction dynamics for market response prediction.

\section{Detailed Experimental Settings}
\label{app:experimental_settings}

\subsection{ADAGE search configuration}
\label{app:shared_search_setting}
\label{app:implementation}

Table~\ref{tab:app_search_hparams} summarizes the search settings shared
across the experiments. Each run contains 100 generations, with one child
candidate generated and evaluated per generation. For parent selection,
$\eta=5.0$ controls sensitivity to the evaluation score, while
$\gamma=0.6$ downweights candidates that have already been selected
frequently. Candidates below $0.8$ of the best current score are excluded
before sampling. The retrieval module places up to 12 Wiki pages in the
search context, and the overview document is updated after every five
generation records. A candidate that fails blueprint validation may be
revised up to three times before being recorded as failed.

\begin{table}[htbp]
    \centering
    \caption{ADAGE search hyperparameters used in the experiments.}
    \label{tab:app_search_hparams}
    \footnotesize
    \begin{tabular}{p{0.62\columnwidth}p{0.25\columnwidth}}
        \toprule
        \textbf{Hyperparameter} & \textbf{Value} \\
        \midrule
        Number of generations & 100 \\
        Child candidates per generation & 1 \\
        Parent score sensitivity $\eta$ & 5.0 \\
        Parent-reuse penalty $\gamma$ & 0.6 \\
        Quality gate ratio & 0.8 \\
        Retrieved Wiki pages $K$ & 12 \\
        Overview update interval & 5 generation records \\
        Maximum blueprint repair attempts & 3 \\
        \bottomrule
    \end{tabular}
\end{table}

\subsection{Simulated bidding policy benchmark}
\label{app:aigb_setting}
\label{app:policy_setting}

\subsubsection{Simulator and offline dataset}

The bidding policy experiment uses the simulated offline advertising
benchmark reported by AIGB-Pearl~\cite{aigb_pearl}. The simulator models a
single day of budget-constrained bidding under sealed-bid, second-price
auctions. Each episode contains 96 intervals of 15 minutes, with 50--300
impression opportunities in each interval.

The simulator contains 30 advertisers, and the offline training set
contains 5,000 trajectories generated by 20 advertisers. Candidate
policies are evaluated at four budget levels: 1.5k, 2.0k, 2.5k, and
3.0k. Table~\ref{tab:app_aigb_env} lists the remaining environment
parameters.

\begin{table}[htbp]
    \centering
    \caption{Simulated bidding policy environment inherited from
    AIGB-Pearl.}
    \label{tab:app_aigb_env}
    \footnotesize
    \begin{tabular}{p{0.52\columnwidth}p{0.36\columnwidth}}
        \toprule
        \textbf{Item} & \textbf{Setting} \\
        \midrule
        Advertisers in simulator & 30 \\
        Logged advertisers & 20 \\
        Offline trajectories & 5,000 \\
        Episode length & 96 steps \\
        Duration per step & 15 minutes \\
        Impressions per step & 50--300 \\
        Budget levels & 1.5k, 2.0k, 2.5k, 3.0k \\
        Budget range & 1,000--4,000 Yuan \\
        Impression value & Positive \\
        Bid price range & 0--10 Yuan \\
        Maximum market price & 10 Yuan \\
        Primary metric & GMV \\
        Additional metrics & BuyCnt, Cost, ROI \\
        \bottomrule
    \end{tabular}
\end{table}

\subsubsection{Policy training settings}

The bidding policy maps the observed trajectory to the bid scaling factor
for the next interval. The initial candidate is a Decision Transformer
(DT)~\cite{chen2021dt}; Table~\ref{tab:app_policy_eval_hparams} reports its
model configuration.

All ADAGE candidates use the same offline data, optimizer settings,
training budget, and simulator. The task-specific baseline results in
Table~\ref{tab:main_exp_sim} are taken directly from
AIGB-Pearl~\cite{aigb_pearl}, while
\revision{the result labeled Initial} is our reproduction of the DT~\cite{chen2021dt} model under
the same benchmark protocol.

\begin{table}[htbp]
    \centering
    \caption{Candidate-evaluation hyperparameters for the bidding policy run.}
    \label{tab:app_policy_eval_hparams}
    \footnotesize
    \begin{tabular}{p{0.52\columnwidth}p{0.36\columnwidth}}
        \toprule
        \textbf{Hyperparameter} & \textbf{Value} \\
        \midrule
        State/action dimension & 16 / 1 \\
        Context length & 20 \\
        Embedding dimension & 64 \\
        Transformer layers / heads & 3 / 1 \\
        MLP dimension & 512 \\
        Attention/residual dropout & 0.1 / 0.1 \\
        Scale / target return & 100 / 1.0 \\
        Action activation & No tanh \\
        \bottomrule
    \end{tabular}
\end{table}

\subsubsection{Evaluation protocol}

The primary evaluation metric is the cumulative GMV obtained over a complete bidding episode. Each policy is evaluated independently under the four budget levels, and the sum of GMV across the four settings is used as the overall evaluation score.

The task-specific comparisons use the same simulator and budget settings.
The baselines reported in the main paper are summarized below.

\textbf{DT}~\cite{chen2021dt} formulates decision making as
  conditional sequence generation and predicts actions from return-to-go,
  state, and action histories.
\textbf{DiffBid}~\cite{guo2024diffbid} generates bidding
  trajectories with a conditional diffusion model and recovers actions
  through inverse dynamics.
\textbf{AIGB-Pearl}~\cite{aigb_pearl} combines a generative planner
  with offline trajectory evaluation and policy search.

\textbf{USCB}~\cite{he2021unified} uses reinforcement learning to
  optimize sequential bidding decisions under budget constraints.
\revision{\textbf{BCQ}~\cite{fujimoto2019bcq},
  \textbf{CQL}~\cite{kumar2020cql}, and
  \textbf{IQL}~\cite{kostrikov2022iql}
  are model-free offline RL baselines.}
\revision{\textbf{MOPO}~\cite{yu2020mopo} and
  \textbf{MORL}~\cite{mou2025morl}
  are model-based offline RL baselines.}

\textbf{AlphaEvolve}~\cite{alphaevolve} evolves executable programs
  using feedback from an external evaluator. We implement this baseline
  with the open-source OpenEvolve framework.\footnote{\href{https://github.com/algorithmicsuperintelligence/openevolve}{https://github.com/algorithmicsuperintelligence/openevolve}.}
\textbf{ShinkaEvolve}~\cite{lange2025shinkaevolve} uses
  population-based program evolution. Its implementation is publicly
  available.\footnote{\href{https://github.com/SakanaAI/ShinkaEvolve}{https://github.com/SakanaAI/ShinkaEvolve}.}
\textbf{AdaEvolve}~\cite{cemri2026adaevolve} adapts exploration to
  the observed search progress. Its implementation is publicly
  available.\footnote{\href{https://github.com/skydiscover-ai/skydiscover}{https://github.com/skydiscover-ai/skydiscover}.}

The three automated discovery baselines use the same initial algorithm,
evaluator, candidate evaluation budget, and LLM configuration as ADAGE.

The complete evaluation configuration is provided in Table~\ref{tab:app_aigb_protocol}.

\begin{table}[htbp]
    \centering
    \caption{Evaluation protocol for the AIGB-Pearl
    bidding policy experiment.}
    \label{tab:app_aigb_protocol}
    \footnotesize
    \begin{tabular}{p{0.52\columnwidth}p{0.36\columnwidth}}
        \toprule
        \textbf{Item} & \textbf{Protocol} \\
        \midrule
        Search objective & Sum of GMV over four budgets \\
        Candidate seed & DT-style policy blueprint~\cite{chen2021dt} \\
        Data regime & Offline logged trajectories \\
        Budget constraint & Episode-level budget feasibility \\

        Evaluation reuse & Same simulator and budget levels as
        AIGB-Pearl~\cite{aigb_pearl} \\
        \bottomrule
    \end{tabular}
\end{table}

\subsection{Bidding environment modeling benchmark}
\label{app:bid2x_setting}

\subsubsection{Task and datasets}

The bidding environment modeling experiment uses the benchmark introduced
by Bid2X~\cite{bid2x}. Given the campaign context, historical bidding
trajectories, observations from the current day, and the bid for the next
interval, the model predicts cost, reward, and win count.

\begin{table}[htbp]
    \centering
    \caption{Basic information of Bid2X datasets.}
    \label{tab:app_bid2x_datasets}
    \scriptsize
    \resizebox{\columnwidth}{!}{%
    \begin{tabular}{llrr}
        \toprule
        \textbf{Dataset} & \textbf{Description} & \textbf{\#Records} & \textbf{\#Traj.} \\
        \midrule
        BCB & Budget constrained bidding & 47,879,102 & 1,128,142 \\
        TR & Target ROAS bidding & 7,601,466 & 187,030 \\
        BS & Budget in $(0,5000]$ & 21,268,728 & 521,240 \\
        BM & Budget in $(5000,50000]$ & 3,353,924 & 78,426 \\
        BL & Budget in $(50000,\infty)$ & 136,520 & 2,934 \\
        D6 & Delivery duration 6--12h & 22,308,744 & 643,386 \\
        D12 & Delivery duration 12--18h & 23,541,560 & 425,948 \\
        D18 & Delivery duration 18--24h & 6,644,174 & 83,762 \\
        \bottomrule
    \end{tabular}}
\end{table}

The benchmark contains eight real-world bidding datasets collected from the Taobao advertising platform. These datasets cover budget-constrained bidding, TargetROAS bidding, advertisers with different budget levels, and campaigns with different delivery durations. Following the Bid2X protocol~\cite{bid2x}, each dataset is divided into training, validation, and test sets with a ratio of \(1:1:1\). The scenario descriptions, dataset sizes, and statistics of Bid, Cost, Reward, and Win count are reported in Tables~\ref{tab:app_bid2x_datasets} and~\ref{tab:app_bid2x_stats}.

\begin{table}[htbp]
    \centering
    \caption{Bid2X dataset statistics.}
    \label{tab:app_bid2x_stats}
    \tiny
    \resizebox{\columnwidth}{!}{%
    \begin{tabular}{lrrrrrrrr}
        \toprule
        & \multicolumn{2}{c}{\textbf{Bid}} & \multicolumn{2}{c}{\textbf{Cost}} & \multicolumn{2}{c}{\textbf{Reward}} & \multicolumn{2}{c}{\textbf{Win count}} \\
        \cmidrule(lr){2-3}\cmidrule(lr){4-5}\cmidrule(lr){6-7}\cmidrule(lr){8-9}
        \textbf{Dataset} & \textbf{Mean} & \textbf{SD} & \textbf{Mean} & \textbf{SD} & \textbf{Mean} & \textbf{SD} & \textbf{Mean} & \textbf{SD} \\
        \midrule
        BCB & 216.18 & 468.37 & 212.92 & 1068.67 & 10.00 & 65.20 & 25.15 & 101.25 \\
        TR & 153.29 & 150.90 & 314.47 & 1417.75 & 15.42 & 180.82 & 28.85 & 103.65 \\
        BS & 96.17 & 162.71 & 233.58 & 491.87 & 12.08 & 58.22 & 30.71 & 85.41 \\
        BM & 172.38 & 288.93 & 1423.41 & 2475.33 & 61.95 & 221.72 & 104.97 & 278.37 \\
        BL & 331.16 & 443.08 & 9800.88 & 13929.62 & 351.39 & 1148.51 & 372.36 & 689.95 \\
        D6 & 174.80 & 161.20 & 281.18 & 1307.49 & 13.48 & 87.47 & 29.60 & 116.15 \\
        D12 & 184.66 & 278.02 & 181.47 & 945.31 & 8.68 & 95.23 & 22.17 & 86.20 \\
        D18 & 220.97 & 331.04 & 140.56 & 762.13 & 5.77 & 38.36 & 19.14 & 77.93 \\
        \bottomrule
    \end{tabular}}
\end{table}

\subsubsection{Candidate evaluation settings}

The environment modeling search starts from the two-layer multilayer
perceptron (MLP) used by Bid2X~\cite{bid2x}. All candidates use the same task interface, data split,
and evaluation procedure. Table~\ref{tab:app_bid2x_protocol} reports the
settings used to train and evaluate generated candidates.

\subsubsection{Evaluation protocol}

Model performance is measured by mean absolute error (MAE), with lower
values indicating better prediction accuracy. Each candidate is evaluated
for cost, reward, and win count on all eight datasets.

For each target, we first average MAE across the eight datasets; the three
target-wise means are then summed to obtain the evaluation score.

The task-specific baselines are summarized below.

\textbf{DLF}~\cite{ren2019landscape} models the market-price
  distribution with a recurrent neural network. Following
  Bid2X~\cite{bid2x}, its
  hidden representation is connected to an MLP that predicts bidding
  outcomes.
\textbf{ADM}~\cite{li2022arbitrary} uses a neighborhood likelihood
  loss for flexible distribution modeling and the same prediction adapter
  as DLF~\cite{ren2019landscape}.
\textbf{MMP}~\cite{bid2x} models relations between control and
  target variables while imposing partial monotonicity.
\textbf{MLP}~\cite{bid2x} directly learns record-level relations
  between control and target variables.

\textbf{iTransformer}~\cite{liu2024itransformer} represents each
  variable sequence as a token and models dependencies across variables.
  Following Bid2X~\cite{bid2x}, it uses complete historical trajectories because the
  current-day trajectory is only partially observed.
\textbf{NST}~\cite{liu2022nst} addresses non-stationarity in
  time-series forecasting.
\textbf{Informer}~\cite{zhou2021informer} is designed for
  long-sequence forecasting.
\textbf{Bid2X}~\cite{bid2x} is trained jointly across all eight
  datasets to model shared bidding dynamics.

The baseline results in Table~\ref{tab:main} are taken directly from
Bid2X~\cite{bid2x}. \revision{The result labeled Initial} is our reproduction of the
MLP~\cite{bid2x} under the same data
split and task interface.

\begin{table}[htbp]
    \centering
    \caption{Evaluation protocol for the Bid2X environment
    modeling experiment.}
    \label{tab:app_bid2x_protocol}
    \footnotesize
    \begin{tabular}{p{0.52\columnwidth}p{0.36\columnwidth}}
        \toprule
        \textbf{Item} & \textbf{Protocol} \\
        \midrule
        Candidate seed & MLP environment model~\cite{bid2x} \\
        Search objective & Sum of target-wise mean MAE \\
        Dataset handling & Eight datasets evaluated under the
        Bid2X~\cite{bid2x} split \\
        Target variables & Cost, reward, win count \\
        Main reported metric & MAE \\
        Candidate loading fraction & 0.001 \\
        Candidate batch size & 16 \\
        Candidate epochs / patience & 10 / 5 \\
        Initial MLP layers / hidden dimension~\cite{bid2x} & 2 / 32 \\
        \bottomrule
    \end{tabular}
\end{table}

\subsection{Knowledge transfer benchmark}
\label{app:auctionnet_setting}

\subsubsection{Dataset and task settings}

The transfer experiment uses AuctionNet~\cite{su2024auctionnet} under the
evaluation protocol adopted by LBM~\cite{li2026lbm}. We evaluate both the
Dense and Sparse variants; the latter contains substantially sparser
conversion feedback. Each dataset contains 9,987 delivery periods with
48 advertisers per period. An advertiser's decisions within one period
form a trajectory of 48 decision steps, yielding 479,376 advertiser-level
trajectories per dataset. The state dimension is 16 and the action dimension is 1. AuctionNet and AuctionNet-Sparse~\cite{su2024auctionnet} differ in their action ranges, CPA constraint ranges, and total conversion ranges. The complete dataset and environment parameters are reported in Table~\ref{tab:app_auctionnet_params}.

\begin{table}[htbp]
    \centering
    \caption{Statistics of the processed AuctionNet and AuctionNet-Sparse
trajectory datasets.}
    \label{tab:app_auctionnet_params}
    \footnotesize
    \begin{tabular}{p{0.43\columnwidth}cc}
        \toprule
        \textbf{Parameter} & \textbf{Dense} & \textbf{Sparse} \\
        \midrule
        Delivery periods & 9,987 & 9,987 \\
        Advertisers per period & 48 & 48 \\
        Advertiser-level trajectories & 479,376 & 479,376 \\
        Decision steps per trajectory & 48 & 48 \\
        Action dimension & 1 & 1 \\
        Action range & $[0,493]$ & $[0,589]$ \\
        Impression value & $[0,1]$ & $[0,1]$ \\
        CPA range & $[6,12]$ & $[60,130]$ \\
        Conversion range & $[0,1512]$ & $[0,57]$ \\
        \bottomrule
    \end{tabular}
\end{table}

\subsubsection{Candidate evaluation settings}

The experiment follows the AuctionNet~\cite{su2024auctionnet} task interface and evaluation
procedure used by LBM~\cite{li2026lbm}. A generated bidding policy receives the historical
delivery states and actions and predicts the action for the next decision
interval. All ADAGE candidates use the dataset dimensions, 48-step
episodes, action ranges, and constraint ranges reported in
Table~\ref{tab:app_auctionnet_params}.

\subsubsection{Evaluation protocol}

The policies are evaluated on both AuctionNet and
AuctionNet-Sparse~\cite{su2024auctionnet}. The
main evaluation metrics are Conversions and Score. Following
LBM~\cite{li2026lbm}, we use
the CPA-penalty exponent $\beta=2$. For $N_{\mathrm{adv}}$ evaluated
advertisers, the resulting score is
\begin{equation}
\mathrm{Score}
=\frac{1}{N_{\mathrm{adv}}}
\sum_{a=1}^{N_{\mathrm{adv}}}
\mathrm{CV}_a
\min\!\left\{
\left(
\frac{\mathrm{CPA}^{\mathrm{real}}_a}
{\mathrm{CPA}^{\mathrm{con}}_a}
\right)^{-\beta},1
\right\},
\label{eq:app_auctionnet_score}
\end{equation}
where $\mathrm{CV}_a$ is advertiser $a$'s total conversion value over the
delivery period, and $\mathrm{CPA}^{\mathrm{real}}_a$ and
$\mathrm{CPA}^{\mathrm{con}}_a$ are its realized and constrained CPA,
respectively. The penalty is one when the CPA constraint is satisfied and
decreases with the degree of violation otherwise.

The transfer experiment uses the sum of Conversions and Score as the
evaluation score. Without warm start, ADAGE begins with an empty overview
document. With warm start, the initial overview is compiled from the final
overview documents of three previous bidding policy runs. Both settings
use the same AuctionNet~\cite{su2024auctionnet} data, candidate-evaluation interface, Q-value
configuration, and search budget.